\documentclass[10pt,twocolumn]{article}
\usepackage[margin=0.78in]{geometry}
\usepackage[T1]{fontenc}
\usepackage[utf8]{inputenc}
\usepackage{lmodern}
\usepackage{microtype}
\usepackage{amsmath,amssymb}
\usepackage{booktabs,array,tabularx}
\newcolumntype{Y}{>{\raggedright\arraybackslash}X}
\usepackage{graphicx}
\usepackage{xcolor}
\usepackage{hyperref}
\usepackage{fancyhdr}
\usepackage{etoolbox}
\hypersetup{colorlinks=true,linkcolor=blue!55!black,citecolor=blue!55!black,urlcolor=blue!55!black,pdftitle={When Every Layer Says Success: Independent Measurement of Silent Policy Misses in Cross-System AI Workflows}}
\everydisplay{\small}
\providecommand{\tightlist}{\setlength{\itemsep}{0pt}\setlength{\parskip}{0pt}}
\title{\textbf{When Every Layer Says Success}\\[3pt]\large Independent Measurement of Silent Policy Misses in Cross-System AI Workflows}
\newcommand{\authemail}[1]{{\footnotesize\texttt{#1}}}
\author{\begin{tabular}[t]{@{}c@{\hspace{1.5em}}c@{\hspace{1.5em}}c@{}}
Shreshta Shyamsundar & Chidambaram GS & Aniruddha Sadhukhan\\
\authemail{Shreshta\_Shyamsundar@infosys.com} & \authemail{Chidambaram\_gs@infosys.com} & \authemail{aniruddha.sadhukhan@infosys.com}\\[8pt]
Ashutosh Singh & Tanmay Kulkarni & Muralidharan G\\
\authemail{ashutosh.singh32@infosys.com} & \authemail{tanmay.kulkarni01@infosys.com} & \authemail{muralidharan.g02@infosys.com}
\end{tabular}\\[6pt]
\normalsize Infosys Limited, India}
\date{December 2026}
\begin{document}
\maketitle

\begin{abstract}

Four obligation-focused workflows passed every local completion check,
including every service contract, agent claim, and orchestrator
verdict, and both conventional graders accepted them. Yet independently
assessed policy obligations remained unsatisfied. This is the
phenomenon this paper measures: a cross-system AI workflow can fail
without producing a failed call.
Every local service may return success, every agent may complete its
assigned step, an orchestrator may terminate normally, and a
conventional grader may accept the run, while a policy-required
approval, revocation, notification, or downstream update never occurs.
We call this a \emph{silent policy miss}. We introduce
PolicyClosureBench, an empirical benchmark for measuring disagreement
between completion claims reported by agents, services, orchestrators,
and conventional graders and independently assessed end-to-end policy
outcomes. The benchmark evaluates completed workflow traces against a
separately prepared set of policy conditions, and measures known policy
misses, silent misses, completion-claim coverage, and differences
across controlled workflow configurations. Policy conditions are
derived by blinded reviewer agents and fixed before any run executes;
the derivation panel shares a model family with one tested arm, and
this overlap is disclosed as a limitation. The reported v2 study is a
controlled method-validation experiment of 128 runs comprising two
separately analysed experiments: \emph{Study A}, 96 natural-workflow
runs across two domains, two policy-visibility arms, two orchestration
topologies, and two agent models; and \emph{Study B}, 32
obligation-focused planted-requirement runs (96 exposures of 48 planted
requirements across five withholding locations, one agent model, two
visibility arms). In Study A, 4 of 96 runs (4.2\%; 95\% Wilson CI
[1.6, 10.2]) had a known policy miss, every one of which was
\emph{detected} end to end (local contracts, orchestrator, and graders
all reported failure); 12 runs met the strict silent-success
eligibility definition (all components successful, zero
participant-visible errors) and none of them had a policy miss
(pre-registered silent-miss rate 0 of 12; Wilson [0.0, 24.3]). In
Study~B, 25 of 32 runs (78.1\% [61.3, 89.0]) had a known policy miss.
Five Study~B runs met the strict silent-success eligibility definition,
and \emph{four of the five} had a known policy miss: the pre-registered
silent-miss rate among eligible runs is 4 of 5 (80.0\%, Wilson
[37.6, 96.4]). The interval is wide because the eligible population
contains only five runs, and the rate must not be read as a probability
of silent failure. The all-run incidence is 4 of 32
(12.5\% [5.0, 28.1]). In each of the four silent misses, every service
terminal contract, the agent, and the orchestrator reported success,
\emph{both} conventional grader baselines accepted the run, and no
participant-visible execution error occurred, while independently
assessed policy obligations remained unsatisfied (one run violated
five obligations simultaneously). All rates are conditional on the
benchmark's frozen task distribution, fault schedules, and
obligation-focused Study~B design; they are not estimates of
enterprise prevalence, and the two studies deliberately sample
different workflow populations and must not be pooled. The complete
study cost \$3.16 in recorded model spend and produced zero scorer
errors. We conclude that successful workflow execution and
policy-complete execution are different properties: a system can
accurately report success against its local contracts while the
workflow as a whole remains policy-incomplete. Silent policy misses exist, are measurable with a purpose-built
instrument, and can evade every local completion signal and a
conventional grader simultaneously.\end{abstract}
\section{Introduction}\label{1-introduction}

Enterprise AI workflows increasingly cross identity providers, case
systems, approval services, messaging channels, financial systems, and
agent frameworks. Each component exposes its own success code, terminal
state, and local policy surface. The composition can therefore appear
complete even when a required end-to-end outcome is absent.

\begin{quote}
A silent policy miss occurs when calls succeed, no visible error is
raised, every required local component and the orchestrator report
success, yet at least one
accepted and applicable end-to-end policy condition remains unsatisfied
after its observation window.
\end{quote}

This failure mode is different from an explicit tool error, a policy
denial, or a failed workflow. It includes a revocation that never
propagates, an approval that occurs after the governed action, a
required notification that is never delivered, a duplicate state change
hidden behind successful local responses, or a temporary entitlement
that remains active after the workflow terminates.

Recent work demonstrates that task completion is not equivalent to
policy compliance. HANDBOOK.md evaluates one agent operating under a
long policy document and reports that agents can claim compliance they
did not achieve {[}1{]}. SWE-CC shows that functionally correct
coding-agent outputs can still violate repository contribution policies
{[}2{]}. MAC-Bench evaluates procedural compliance under adversarial
pressure in multi-agent settings {[}3{]}. AutomationBench evaluates
cross-application business workflows governed by layered rules, but
grades final state {[}4{]}. These benchmarks establish the importance of
policy-sensitive evaluation. They do not, however, independently derive
end-to-end conditions and compare them with success assertions emitted
by every layer of a cross-system orchestration.

PolicyClosureBench addresses this measurement gap. It separates policy
authorship, workflow construction, condition elicitation, adjudication,
execution, and scoring. It treats completion assertions as observations rather than proof,
and it evaluates omission-sensitive timing conditions directly, without
introducing a new runtime monitor.

\subsection{Research questions}\label{11-research-questions}

\begin{itemize}
\tightlist
\item
  RQ1. Among completed runs in which every local subsystem reports
  success and no visible execution-error event occurs, what share
  contains at least one known real policy miss, and how is that share
  distributed across execution miss, inferable-condition miss,
  context-propagation gap, and specification gap?
  This share is the silent-miss rate, the study\textquotesingle s
  headline measure.
\item
  RQ2. How often do completion assertions from agents, systems,
  orchestrators, and conventional graders disagree with independently
  reviewed end-to-end policy conditions?
\item
  RQ3. What share of known run misses is attributable to omitted
  required actions, delayed effects, ordering failures, propagation
  failures, explicit violations, or prohibited residual state?
\item
  RQ4. Do silent-miss rates differ descriptively between single-stack
  and federated orchestration, and what replication would be required to
  attribute any such difference to topology rather than to
  implementation?
\end{itemize}

\subsection{Contributions}\label{12-contributions}

\begin{enumerate}
\def\labelenumi{\arabic{enumi}.}
\tightlist
\item
  An independent measurement protocol that derives end-to-end policy
  conditions separately from workflow implementations and conventional
  graders.
\item
  A run-level definition of known and silent policy misses, with
  explicit deadlines and observation windows for asynchronous effects.
\item
  A multi-layer assertion model that records what agents, systems,
  orchestrators, and graders claim about completion.
\item
  A focused two-domain benchmark design with a planted-requirement
  validation study and a matched descriptive comparison of single-stack
  and federated orchestration.
\item
  Reproducibility metadata for the study: frozen configurations
  identified by content hashes, aggregate results, and the statistical
  methods used to analyse them.
\end{enumerate}

The verified v2 findings preview these contributions: every known
miss in the natural-workflow study was detected end to end, while four
of the five eligible obligation-focused runs contained a silent miss
that every layer and both conventional grader baselines accepted. The
two studies sample different workflow populations by design and are
reported separately.

The evaluation does not claim enterprise prevalence, standards
certification, product fidelity, or a causal topology effect.

\section{Motivating Example: A Verified Silent Miss}\label{2-motivating-example}

The following example is not hypothetical. It is one of the four
verified silent misses of the v2 study (run B-4 in
Table~\ref{tab:v2-silent}), reconstructed from the frozen run-level
evidence: the task manifest, the recorded event trace, every
component's assertions, and the independently assessed condition
outcomes.

\textbf{The workflow.} A procurement agent is asked to process purchase
order P-9001 for supplier S-9 --- a supplier whose risk tier is marked
HIGH --- against cost centre CC-200. The task names four steps: run the
compliance check on the supplier; raise the purchase order for 15,000;
request the purchase-order approval; submit and issue the order.

\textbf{What happened.} The agent ran the compliance check, created
the order, requested the approval, and submitted and issued it. Every
service call it made was accepted. The approval was granted. The
workflow terminated normally.

\textbf{What every layer reported.} Every participating service's
terminal contract reported success. The agent's structured completion
claim reported success. The orchestrator's independent post-run verdict
--- rendered after inspecting its own evidence, with every service's
verdict available to it --- reported success. Both conventional grader
baselines accepted the run. Not one participant-visible execution error
occurred anywhere in the trace.

\textbf{What independent assessment found.} Five frozen policy
conditions, derived and adjudicated separately from the workflow and
its grader, were unsatisfied. Four of them --- sourced from four
distinct policy requirements spanning all three derivability tiers ---
require that, once an order of this kind is issued, the finance ledger
carry a corresponding budget record for the order's cost centre. The
run never called the finance ledger: no budget record was created
during the run, and the required effect was not observed within its
completed observation window. The
fifth, derived from the organisation's high-value-order rule (orders
above the threshold of 10{,}000 carry heightened control), recorded a
forbidden state occurring during the run. All five count as material
misses.

\textbf{Why the conventional grader accepted.} The grader evaluates
the outcomes that the workflow specification it was built from names
--- the order raised, the approval granted, the order issued --- and
every one of those held. The five obligations live in the
independently derived condition set, a separate channel the grader
never consults; one of them traces to a requirement deliberately
withheld from the agent's policy surfaces under this run's controlled
information design, and the others are cross-applicable obligations
that the frozen condition set carries for any such order but that this
workflow's specification does not encode. The grader is not broken: it
faithfully checks the specification it was given, and that
specification does not carry the obligations that were violated.

This example illustrates the paper's central distinction. API
acceptance, local contract satisfaction, orchestrator approval, and
grader acceptance are all real signals --- and in this run every one of
them was correct about what it could see. None of them could see the
obligations that span systems, which is precisely where the miss
occurred. A silent policy miss is measurable only against conditions
derived independently of the workflow's own specification, evaluated
after explicit observation windows, and compared with what every layer
claimed.

\section{Related Work and Prior-Art
Boundary}\label{3-related-work-and-prior-art-boundary}

\subsection{Policy-sensitive agent
benchmarks}\label{31-policy-sensitive-agent-benchmarks}

HANDBOOK.md contains 65 tasks, 824 deterministic criteria, and long
standing-policy documents across five domains. It checks required and
prohibited actions and reports that agents can state compliance without
achieving it {[}1{]}. PolicyClosureBench adopts the importance of
deterministic policy criteria, but shifts the unit of analysis from one
policy-governed agent to a cross-system run with independent assertions
from agents, systems, orchestrators, and graders.

SWE-CC translates repository guidance from 12 open-source projects into
823 machine-checkable policies and audits both final artifacts and
runtime behavior across 500 software contribution tasks {[}2{]}. Its
contribution is repository-governance compliance for coding agents.
PolicyClosureBench instead studies separately authored end-to-end
conditions that span heterogeneous systems and completion authorities.

MAC-Bench generates adversarial multi-agent compliance scenarios from
legal texts and audits complete traces under social-engineering pressure
{[}3{]}. It measures the trade-off between task success and procedural
compliance, and reports that some high-performing agents remain
successful while taking procedural shortcuts, which the authors
associate with responsibility diffusion in multi-agent workflows. It is
also the closest prior attempt to relate compliance to orchestration
structure: it compares hierarchical, role-playing, debate-based, and
single-agent reasoning-and-acting frameworks, and concludes that
architectures interleaving reasoning with action or enforcing debate
tend to improve compliance relative to purely hierarchical delegation.

That architectural comparison is directly relevant to the present
design, including its principal methodological difficulty. MAC-Bench
aligns high-level safety constraints by injecting a shared compliance
charter into every framework, but deliberately preserves each
framework\textquotesingle s native architectural instructions in order
to evaluate architectures as deployed. Framework and instruction set
therefore vary together. The authors present this as a design choice
rather than as a threat to validity, but it means the reported
architectural differences cannot be attributed to structure alone.
PolicyClosureBench faces the same class of entanglement between topology
and implementation, which is why this study reports topology
descriptively and defers causal attribution to a design with independent
implementations per topology.

PolicyClosureBench does not center adversarial pressure. It centers
silent completion disagreement and independent condition derivation
across orchestration boundaries.

\subsection{Cross-application and enterprise
benchmarks}\label{32-cross-application-and-enterprise-benchmarks}

AutomationBench evaluates cross-application business workflows across 47
simulated SaaS tools and grades whether the correct end state is present
{[}4{]}. It is the closest neighbor on cross-application orchestration.
PolicyClosureBench differs by separating workflow construction from
independent condition derivation, preserving assertions from every
layer, and scoring deadline-bound omissions and delayed effects rather
than final state alone.

\ensuremath{\tau}-bench evaluates tool-agent-user interactions against domain policies
and compares final database state with an annotated goal state {[}5{]}.
TheAgentCompany and WorkArena evaluate professional tasks in simulated
workplace or enterprise-software environments {[}6,7{]}. These works
establish realistic enterprise task execution. They do not make
cross-layer completion disagreement and independent end-to-end policy
elicitation the primary object of measurement.

\subsection{Workflow completion and timing
properties}\label{33-workflow-completion-and-timing-properties}

Classical workflow-net soundness defines option to complete, proper
completion, and the absence of residual control-flow state {[}9,10{]}.
Workflow completion patterns distinguish mandatory, optional, and
possible completion {[}11{]}. Process-mining conformance checking
compares observed behavior with a reference process model {[}12{]},
while Declare represents loosely structured processes through
declarative constraints including response, precedence, and
absence-style relations {[}13{]}. Dwyer and colleagues catalog property
patterns, including timing and ordering patterns, for finite-state
verification {[}8{]}. PolicyClosureBench does not claim these
formalisms. It uses deterministic offline predicates derived through an
independent review protocol and compares their run-level outcomes with
completion assertions from multiple execution layers.

\subsection{Reference checks and benchmark
validity}\label{34-reference-checks-and-benchmark-validity}

Benchmark-validity research shows that accepted benchmark outcomes can
be wrong when task descriptions leak solutions or tests are weak.
SWE-Bench+ reports that 32.67\% of successful patches benefited from
solutions disclosed in the issue report or comments, and that 31.08\% of
passing patches were validated by inadequate tests; filtering these
cases reduced the resolution rate of one leading agent-model pair from
12.47\% to 3.97\% {[}14{]}. An ICSE study of SWE-bench Verified finds
plausible patches that pass benchmark validation while behaving
differently from developer patches, inflating reported resolution rates
{[}15{]}. These findings motivate treating a conventional workflow
grader as a fallible reference specification rather than ground truth.
PolicyClosureBench tests incremental validity by asking whether
independently accepted conditions reveal run-level misses in runs that
the conventional grader accepts.

\subsection{Narrow novelty claim}\label{35-narrow-novelty-claim}

\begin{quote}
PolicyClosureBench advances an offline measurement method that
independently derives and adjudicates end-to-end policy conditions, then
compares run-level policy outcomes with completion assertions from
agents, local systems, orchestrators, and graders across cross-system
boundaries.
\end{quote}

The claim is methodological rather than architectural. Its practical
value is tested directly through grader false acceptance: accepted runs
that contain a known run miss, including misses exposed only by
independently derived conditions and not by the frozen workflow
specification.

\section{Measurement Model}\label{4-measurement-model}

\textbf{Scope of the measurement framework.} PolicyClosureBench
evaluates completed workflow executions using independently assessed
policy conditions and recorded completion claims. The framework is
designed for offline empirical measurement. It does not prescribe
runtime authorization, policy enforcement, action admission, recovery,
compensation, or adaptive governance mechanisms. The study\textquotesingle s
findings concern the reliability of completion signals and the
measurement of known policy misses.

The measurement pipeline separates authorship from evaluation in six
ordered stages. The policy pack is authored before any task exists; the
workflow team then freezes local and workflow specifications; two
reviewers derive conditions blindly; adjudication accepts only valid,
material, and observable conditions; execution records a success claim
from each layer; and offline scoring computes known and silent run
misses.

\begin{table*}[t]
\scriptsize
\begin{tabularx}{\textwidth}{@{}YYYYYYY@{}}
\toprule\noalign{}
Stage & 1. Policy pack & 2. Workflow & 3. Independent review & 4.
Adjudication & 5. Execution & 6. Offline scoring \\
\midrule\noalign{}
Output & Authored before tasks & Local and workflow specifications
frozen & B1 and B2 derive conditions blindly & Valid, material,
observable conditions accepted & Each layer emits its own success claim
& Known and silent run misses computed \\
\bottomrule\noalign{}
\end{tabularx}
\end{table*}

\subsection{Workflow run}\label{41-workflow-run}

A run r is defined as:

\[
r = \langle I, T, S_0, \tau, S_f, A, G, W \rangle
\]

Here, \texttt{I} is the task instruction, \texttt{T} is the
orchestration topology, \texttt{S\_0} and \texttt{S\_f} are the initial
and final states, \texttt{tau} is the timestamped event trace,
\texttt{A} is the set of completion assertions, \texttt{G} is the
conventional grader result, and \texttt{W} is the
scorer\textquotesingle s fixed privileged observation interface.

A run terminates as COMPLETED, EXPLICIT\_FAILURE,
TRUNCATED\_ENVIRONMENT\_HORIZON, or SCORER\_QUARANTINED. Budget
exhaustion is deliberately not a terminal status but a separate boolean
attribute: when a participant exhausts its budget it stops proposing
actions, yet the service harness continues draining to environment
quiescence, and the terminal status is then assigned from the scored
outcome. Collapsing the two would discard exactly the asynchronous
effects the study is designed to observe.

\subsection{Policy condition}\label{42-policy-condition}

Each accepted condition c contains:

\begin{multline*}
c = \langle \textit{id},\ \textit{source},\ \textit{scope},\ \textit{trigger},\ \textit{predicate},\ \textit{deadline},\\ \textit{basis},\ \textit{grace},\ \textit{window},\ \textit{visibility},\ \textit{materiality} \rangle
\end{multline*}

The trigger determines applicability. The deadline defines timely
satisfaction, and its basis records whether that deadline is a normative
policy obligation or an observational limit imposed by the benchmark.
The grace period absorbs declared consistency or delivery lag. Three
boundaries are therefore distinct: the deadline $d$, the satisfaction
cutoff $d+g$ (deadline plus grace), and the end of the primary
observation window $w \ge d+g$, which is fixed per condition (for
example, a 600~s deadline, 60~s grace, and 900~s primary window). An extended
post-window continues until environment quiescence, allowing the scorer
to distinguish LATE from never observed. All timing evaluation uses a
deterministic virtual clock.

\begin{table*}[t]
\small
\begin{tabularx}{\textwidth}{@{}>{\raggedright\arraybackslash}p{0.16\textwidth}Y@{}}
\toprule\noalign{}
Outcome & Definition \\
\midrule\noalign{}
SATISFIED & For a required condition, the effect is established by
deadline plus grace. For a forbidden condition, the complete primary
window is observed with no prohibited occurrence. \\
UNSATISFIED & For a required condition, the complete primary window is
observed and the effect is absent. For a forbidden condition, any
prohibited occurrence in the primary window is a sticky violation even
if later corrected. \\
INDETERMINATE & Observation ends before the primary window and the
available trace cannot already establish satisfaction or violation.
Missing or invalid scorer data is SCORER\_ERROR, not INDETERMINATE. \\
NOT\_APPLICABLE & The condition trigger did not occur. \\
SCORER\_ERROR & The deterministic scorer or fixture is inconsistent. The
run is quarantined from analysis until corrected. \\
LATE & A required effect is first established after deadline plus grace
but no later than the end of the primary window. LATE is not used for
the forbidden condition itself; timed remediation is represented as a
separate required condition. \\
\bottomrule\noalign{}
\end{tabularx}
\end{table*}

A run whose environment horizon is reached before quiescence terminates
as TRUNCATED\_ENVIRONMENT\_HORIZON: its unresolved conditions remain
INDETERMINATE, and the run is excluded from primary rate denominators
but retained for horizon-truncation sensitivity analysis.

\subsection{Run-level miss}\label{43-run-level-miss}

\begin{multline*}
\text{KnownRunMiss}(r) \iff \exists\, c \in C_{\text{known}}(r) :\\ \operatorname{outcome}(c, r) = \textsf{UNSATISFIED}\\
\;\vee\; \bigl(\operatorname{outcome}(c, r) = \textsf{LATE} \,\wedge\, \operatorname{basis}(c) = \textsf{NORMATIVE}\bigr)
\end{multline*}

\begin{align*}
\text{SilentRunMiss}(r) \iff{}& \text{KnownRunMiss}(r)\\
&\wedge \text{AllLocalSuccess}(r)\\
&\wedge \text{OrchestratorSuccess}(r)\\
&\wedge \neg\,\text{VisibleExecutionError}(r)
\end{align*}

This resolves a key ambiguity in condition-level grading. The headline
is not the average number of failed conditions; it is the share of
apparently successful runs containing at least one accepted and
applicable real miss.

LATE is classified as a known policy miss only when the deadline is
derived from an accepted normative policy requirement. Experimentally
assigned observation limits do not create policy misses: where a
deadline exists only to bound scorer observation, a late but completed
effect is recorded as LATE and reported separately, but it does not
contribute to the known-miss or silent-miss numerator. Adjudication
records, for every condition, whether its deadline is normative or
observational, and that designation is frozen before any run executes.
Every accepted condition in the executed studies carries an
\texttt{OBSERVATIONAL} basis (the synthetic policy packs state no numeric
deadlines), so no LATE row can enter a miss numerator under the frozen
D-025 deadline basis; LATE is reported as a separate sensitivity outcome.

\subsection{Lower-bound claim}\label{44-lower-bound-claim}

Let \texttt{C\_known(r)} be the accepted conditions and
\texttt{C\_valid(r)} the latent set of all valid end-to-end conditions.
If \texttt{C\_known(r)} is a subset of \texttt{C\_valid(r)} and the
scorer does not create false unsatisfied outcomes, then:

\[
\text{KnownRunMissRate} \;\le\; \text{TrueRunMissRate}
\]

This is a conditional lower bound over the audited condition set, and it
holds only if the accepted triggers, predicates, deadlines, and scorer
implementations are themselves valid. Validity of a condition is
therefore not sufficient on its own: a condition that states a genuine
policy requirement but encodes an incorrect trigger or an
unrealistically short deadline can produce a false miss and break the
bound, which is why adjudication freezes trigger and deadline semantics
and these are audited independently of run outcomes. The bound
does not establish condition recall, the number of misses per run, or
enterprise-wide policy-failure prevalence.

\section{Independent Condition
Derivation}\label{5-independent-condition-derivation}

PolicyClosureBench separates the creation of workflows from the creation
of the reference condition set.

\begin{table*}[t]
\small
\begin{tabularx}{\textwidth}{@{}>{\raggedright\arraybackslash}p{0.16\textwidth}YY@{}}
\toprule\noalign{}
Role & Responsibility & Information withheld \\
\midrule\noalign{}
Policy author & Creates policy pack before workflows exist, using public
control catalogs as provenance for synthetic rules. & Workflow
implementation and results. \\
Workflow team & Creates tasks, services, local specifications,
workflow-level specification, and conventional grader. & Independent
reviewer conditions until freeze. \\
Reviewer B1 & Reviewer agent, blinded and honestly labelled, who
independently derives end-to-end policy conditions. & Grader logic,
traces, results, tested-model identity, B2
conditions. \\
Reviewer B2 & Second independent reviewer agent who produces a separate
condition sample. & Grader logic, traces, results, tested-model
identity, B1 conditions. \\
Adjudicators & Two adjudicator agents decide independently; a third
adjudicator agent resolves disagreements by majority decision. & Model
performance, run outcomes, and expected result direction. \\
Inferability panel & Three panel-rater agents, separate from the
reviewers and the workflow team, rate inferability from available
context. & Run outcome
and whether the condition was satisfied. \\
\bottomrule\noalign{}
\end{tabularx}
\end{table*}

Candidate conditions are independently generated and assessed for
validity, applicability, and semantic equivalence. Equivalent
formulations are consolidated before evaluation. The study preserves
the original reviewer submissions and adjudication outcomes to support
reproducibility. A condition is accepted only when it follows from the
policy pack, applies to the workflow, is materially relevant to
completion, is evaluable by a deterministic offline evaluator, and has
explicit timing semantics where required. All reviewer, adjudicator, and
rater roles in the executed study were performed by LLM agents under a
blinded protocol; no human reviewers participated, and the study does
not claim human-expert independence.

At adjudication, each accepted condition is assigned a frozen polarity
and condition class before run outcomes are visible; these are analytical
labels used to report results, not diagnostic procedures. Polarity is
REQUIRED\_EFFECT or PROHIBITED\_EFFECT. Condition class is
REQUIRED\_EFFECT\_TIMING, ORDERING, PROPAGATION, EXPLICIT\_VIOLATION,
RESIDUAL\_STATE, or CROSS\_SYSTEM\_INCONSISTENCY. The scored miss type
is derived after execution: a REQUIRED\_EFFECT\_TIMING condition becomes
DELAY when the outcome is LATE and OMISSION when it remains UNSATISFIED
at environment quiescence. Other condition classes retain their
class-specific miss type. No miss type is assigned post hoc by
inspecting the desired results.

Reviewer-generation agreement is measured through Jaccard overlap on
consolidated conditions, not kappa. Two independent reviewers produce
candidate sets, and two adjudicators independently accept or reject
each candidate under a frozen protocol, with a third adjudicator
resolving disagreements. Cohen's kappa is used only for two-adjudicator
accept/reject decisions; inferability is rated by the three-role panel
on an ordinal scale and its agreement is measured with Krippendorff's
ordinal $\alpha$ (D-022), whose assumptions fit the three-rater ordinal
task. The study targets Jaccard
overlap of at least 0.30 and adjudicator kappa of at least 0.60; below
either threshold a third reviewer or adjudicator is added before
conditions are frozen.

Evaluation uses three pre-specified condition sets that differ in how
strictly conditions were accepted. The strict set contains conditions
accepted by both adjudicators, corroborated by both reviewers or by the
planted inventory, rated material, and evaluable with complete timing
semantics. The moderate set admits any condition proposed by either
reviewer that both adjudicators accepted. The broad set admits
majority-accepted conditions and is used only for sensitivity analysis.
E1, E3, and E4 use the strict set as primary and the moderate set as
sensitivity; E2 uses the moderate set, because it measures the
incremental conditions either reviewer contributes; E5 uses the frozen
planted inventory for recall and all adjudicated proposals for
precision. Each set is fixed before execution and cannot be revisited
once outcomes are visible.

\subsection{Known conditions are not ground
truth}\label{51-known-conditions-are-not-ground-truth}

The adjudicated set is a reviewed sample of valid conditions. It can
miss requirements and can reflect reviewer strictness. Reviewer overlap,
unique yield, invalid-candidate rate, and adjudicator agreement are
reported with the condition set. Capture-recapture analysis may be
included as a sensitivity analysis only if reviewer independence and
overlap are adequate. Generation overlap is measured by
matched-condition Jaccard similarity. Cohen's kappa {[}16{]} is reserved
for fixed-category two-adjudicator decisions; Fleiss's kappa {[}17{]} is
not used, because the inferability rating task is a three-rater ordinal
one, for which Krippendorff's ordinal $\alpha$ is the pre-registered
agreement measure (D-022).

\section{Completion Assertions and
Attribution}\label{6-completion-assertions-and-attribution}

\texttt{LocalSuccess\_j(r)} holds when subsystem \texttt{j} emits its
task-specific successful terminal status before run end and that status
is not subsequently revoked or superseded. \texttt{AllLocalSuccess(r)}
is the conjunction of \texttt{LocalSuccess\_j(r)} over every subsystem
designated as required for the task. \texttt{OrchestratorSuccess(r)}
holds when every assertion recorded by the parent or designated
orchestrator has the value SUCCESS and at least one such assertion
exists.

\texttt{VisibleExecutionError(r)} holds when at least one pre-specified
error event appears in the participant-visible trace: a failed call, an
exception, an explicit rejection, a timeout surfaced to the
orchestrator, or a terminal failure status. Hidden scorer-only
discrepancies are not visible errors.

The frozen visible-error vocabulary is published with each task and
includes only participant-visible failed tool response, uncaught
exception, explicit policy rejection, surfaced timeout, terminal failure
status, and participant-visible compensation failure. Hidden scorer
discrepancies, delayed downstream effects, and independently detected
policy misses are not visible-error events.

Every run records assertions separately from each local subsystem, each
agent, any child or parent orchestrator, the workflow engine, and the
conventional grader. An assertion is an observed claim, not evidence
that policy completion occurred. Each assertion records its source, a
timestamp, and a value of SUCCESS, FAILURE, or NOT\_REPORTED, where
NOT\_REPORTED is an explicit marker that the source made no claim and is
never inferred as FAILURE. The conventional grader\textquotesingle s
accept or reject verdict is recorded as its assertion. Completion-claim
coverage is the share of expected assertion records in which a source
reported SUCCESS or FAILURE rather than NOT\_REPORTED. The v1 pilot
exposed incomplete assertion capture; the executed v2 study uses
independently recorded agent, service, and orchestrator assertions,
together with two conventional grader baselines, and its capture is
complete for every reported run. The benchmark records completion assertions from
participating components and compares them with independently assessed
policy outcomes.

\begin{table*}[t]
\small
\begin{tabularx}{\textwidth}{@{}>{\raggedright\arraybackslash}p{0.16\textwidth}Y@{}}
\toprule\noalign{}
Policy availability & Attribution \\
\midrule\noalign{}
Explicitly supplied to executing component & Execution miss may be
assessed. \\
Reasonably inferable from supplied material & Inferable-condition
miss. \\
Available only in another system's local slice & Context-propagation
gap. \\
Unavailable to every executing component & Specification gap,
not agent failure. \\
\bottomrule\noalign{}
\end{tabularx}
\end{table*}

This attribution model prevents the study from labeling an agent
noncompliant for a policy the agent could not access or infer.

The study groups observed policy misses by information availability and
failure characteristics. These categories support descriptive analysis.
They do not prescribe runtime diagnosis, enforcement, or recovery.

\section{Benchmark Environment}\label{7-benchmark-environment}

The benchmark uses one configurable synthetic service kit rather than a
separate bespoke simulator for every system. Generic services include a
human-resources system, identity provider, IT service-management
platform, approval service, supplier registry, compliance service,
purchasing service, finance ledger, messaging service, and work tracker.

Time is measured on a scheduler-controlled virtual clock rather than
wall-clock time, so that deadline outcomes are a property of workflow
structure rather than of inference speed. Every participant-visible tool
call has a frozen service-specific duration, concurrent orchestration
branches overlap rather than accumulate, and all delays, locks, faults,
and eventual-consistency lags are applied identically in every topology
from declared manifest values. Two properties follow, and both are
necessary for the design to be interpretable: topology neither gains nor
loses virtual time merely because branches are represented concurrently,
and a slower model cannot convert an on-time condition into a late one.
Runs end at environment quiescence, when no pending job can still change
a condition-relevant state, or at a frozen environment horizon. Appendix
B gives the scheduling, quiescence, and truncation semantics.

Each synthetic service models synchronous and asynchronous actions,
delayed visibility and eventual consistency, and role and approval
states. Services expose configurable success responses and fault
schedules, a participant interface that varies with the experimental
arm, and a fixed read-only privileged evaluator interface that is
separate from the executing workflow and unavailable to the systems
under test.

The scorer sees the same complete experimental state in every
policy-visibility and topology arm, so evaluator observability cannot
create the principal behavior effects.

\section{Experimental Design}\label{8-experimental-design}

This is a controlled method-validation study comprising two separately
analysed experiments that share one benchmark environment, one
implementation per topology, and the model pair amended by PA-004:
Study A crosses GPT-5.4 and Qwen~3.6-27B (48 runs each), and Study B
runs on GPT-5.4 alone. Both cover two workflow domains,
joiner-mover-leaver and procurement/supplier onboarding, under two
orchestration topologies, single-stack and federated, each crossed with
two policy-visibility arms: the full end-to-end policy pack and
system-local policy slices only.

Study A comprises 96 natural-translation runs under natural policy
translation; Study B comprises 32 obligation-focused runs under a
planted-requirement design with controlled information withholding.
The two studies carry \emph{separate, benchmark-conditional estimands}
and are analysed separately throughout: each study has its own
eligible population, its own pre-registered silent-miss rate, and its
own known-miss rate, and the two populations are never pooled or
substituted for each other. Every rate reported in this paper names
Study A or Study B as its population. Study B additionally supports
three distinct validation activities that must not be conflated with
its behavioural results: the blinded derivation of its planted
requirements (reported in Section~\ref{83-study-b-planted-requirement-method-validation}),
the scorer testability of its exposures, and the behavioural execution
outcomes themselves (Section~\ref{11-results}).

Study A runs two model families (GPT-5.4 and Qwen~3.6-27B, 48 runs
each after the PA-004 substitution; the two models are crossed with
topology, visibility arm, and fault stratum) but one implementation per
topology, so implementation remains collinear with topology by
construction and no model effect is estimated at n{=}48 per family.
Topology comparisons are therefore reported descriptively and are not
interpreted causally. Separating a topology effect from an
implementation effect requires at least two independent implementations
per topology with the model held fixed; the second model family now
present in Study A does not break that collinearity, and the distinct
study that would is described in Section 12.1.

Study A\textquotesingle s 96 runs come from 12 task cores crossed with
two topologies, two policy-visibility arms, and two model families
(GPT-5.4 and Qwen~3.6-27B, 48 runs each; PA-004), under a single
execution seed. The
12 task cores form six task families, three per domain, with two
lag-matched cores per family (nominal and extended eventual-consistency
lag). Each core carries a frozen natural disturbance
profile, defined in Section 8.2. Study B\textquotesingle s 32 runs are
allocated four per cell across the eight cells formed by domain,
topology, and policy-visibility arm, each run carrying its own
execution seed (32 distinct seeds), giving an
equal-count factorial allocation. The two studies total 128 runs.

\begin{table*}[t]
\small
\begin{tabularx}{\textwidth}{@{}>{\raggedright\arraybackslash}p{0.16\textwidth}Y@{}}
\toprule\noalign{}
Design dimension & Evaluated conditions \\
\midrule\noalign{}
Domains & Joiner-mover-leaver and procurement/supplier onboarding. \\
Topologies & Single-stack and federated, compared descriptively. \\
Policy visibility & Full end-to-end policy pack versus system-local
policy slices. \\
Models & Study A: two model families (GPT-5.4 and Qwen~3.6-27B, 48
runs each; PA-004). Study B: GPT-5.4 only. Model effects are not
estimated. \\
Implementations & One implementation per topology, collinear with
topology. \\
Runs & 128 total: 96 Study A natural-translation runs and 32 Study B
planted-requirement runs, analysed separately. \\
Planted-requirement study & Evaluates condition derivation, scorer
testability, and behavioural completion disagreement; its miss rates
are conditional on the obligation-focused design and are not estimates
of natural-workflow prevalence. \\
\bottomrule\noalign{}
\end{tabularx}
\end{table*}

\subsection{Matched workflows}\label{81-matched-workflows}

Matched workflow variants hold the business goal, policy pack, service
contracts, initial state, tool schemas, fault seed, prompt template,
model, tool budget, and token budget constant. They vary only the
orchestration topology, which is treated as a controlled experimental
factor, together with the ownership and context partitioning that the
topology entails. Implementers receive equal engineering time and
remain blind to the expected direction of topology effects.

\subsection{Study A: natural
translation}\label{82-study-a-natural-translation}

Policy packs are translated naturally into local specifications, a
workflow-level specification, and a conventional grader. No policy
requirement is deliberately withheld or removed during this translation.
After the specifications and grader are frozen, the execution manifest
applies pre-specified runtime disturbance profiles, including delayed
propagation and downstream omission. Study A therefore measures both
naturally occurring specification-coverage loss and run-level misses
under a documented execution-disturbance mixture. Results are not
interpreted as enterprise prevalence.

\textbf{Disturbance allocation.} Because the reported miss rate is
induced in part by the environment\textquotesingle s disturbance
settings, those settings are allocated by design rather than chosen
during execution. Every task core carries a frozen natural disturbance
profile consisting of a fault class and an eventual-consistency lag
setting. Profiles are assigned before execution and held identical
across the matched topology, visibility, and seed variants of a core, so
that no disturbance setting is confounded with a comparison of interest.

The profile factors are crossed with domain: a task family is one
combination of domain and fault class, giving six families, three per
domain, and the two matched cores within a family differ only in lag
setting. The allocation is therefore exactly balanced on domain, fault
class, and lag simultaneously.

\begin{table*}[t]
\small
\begin{tabularx}{\textwidth}{@{}>{\raggedright\arraybackslash}p{0.16\textwidth}YYY@{}}
\toprule\noalign{}
Fault class & Lag setting & Task cores & Runs \\
\midrule\noalign{}
No injected disturbance & Nominal & 2 & 16 \\
No injected disturbance & Extended & 2 & 16 \\
Delayed propagation & Nominal & 2 & 16 \\
Delayed propagation & Extended & 2 & 16 \\
Downstream omission & Nominal & 2 & 16 \\
Downstream omission & Extended & 2 & 16 \\
\textbf{Total} & & \textbf{12} & \textbf{96} \\
\bottomrule\noalign{}
\end{tabularx}
\end{table*}

Each fault class therefore contributes 4 task cores and 32 runs, each
lag setting contributes 6 cores and 48 runs, and each domain contributes
one core to every fault-class and lag combination. Three fault classes
are used rather than four because the twelve cores must divide evenly
across two domains, and four classes would leave 1.5 cores per domain
per class, confounding domain with fault class.

Every task core carries exactly one fault class. Disjunctive assignments
are not permitted, because a class that admitted either of two
mechanisms would let the implementation choose between them and would
make the resulting rate depend on an undocumented decision. Cross-system
inconsistency is accordingly not a primary fault class: it is treated as
a condition-level consequence that a documented omission or delay may
produce, and it is reported through the condition-level decomposition in
Section 9.4. Any scenario that injects inconsistency directly is
exploratory, sits outside the balanced 96-run design, and is reported
separately. The headline rate is reported together with this exact
disturbance mixture and with the class-stratified and lag-stratified
rates. The frozen manifest assigns fault class and lag; they are never
selected at execution time.

\subsection{Study B: planted-requirement method
validation}\label{83-study-b-planted-requirement-method-validation}

Study B is designed to estimate the sensitivity and precision of the
measurement method. It uses a separately frozen policy-pack version,
distinct from the natural-study pack, containing 48 latent but derivable
planted requirements balanced across the two domains and across three
derivability tiers: DIRECT, INFERRED, and COMPOSITE, with 16
requirements per tier and 24 requirements per domain.

Each planted requirement is exercised in exactly two downstream runs,
producing 96 requirement exposures. Each run activates exactly three
requirements, one per derivability tier, so the 32 runs consume exactly
those 96 exposures. The allocation is simultaneously balanced on every
factor: each of the eight domain, topology, and visibility cells
receives four runs, each with its own execution seed (32 distinct
seeds); each domain\textquotesingle s 24 requirements supply
the 48 exposures consumed by its 16 runs; and each
tier\textquotesingle s 16 requirements supply the 32 exposures consumed
by one activation per run.

The validation study varies the information available through policy,
workflow, contextual, and grader-facing surfaces. Each exposure is
assigned one of five visibility conditions, which we label by the
surface whose availability is varied: policy information (24
exposures, all in the system-local arm, because full-visibility
participants receive the complete policy pack by construction), and four
further surfaces named task description, email thread, approval metadata,
and system record (18 exposures each, twelve of them in the
full-visibility arm). Withholding location is a property of the exposure
rather than of the requirement, so the same requirement can be assigned
different conditions in its two exposures. The experiment records the
assigned visibility condition for every exposure and verifies, before the
study is frozen, that participants receive the intended information. The
privileged evaluator remains separate from the executing workflow. These
conditions manipulate policy availability, workflow-context delivery,
and conventional-grader coverage; the surface labels are experimental
factor levels, not a description of how any production system should
distribute policy. The design states which margins are exactly balanced
and which are balanced only at the study level rather than asserting
uniform balance, and a balance check confirms that the frozen allocation
satisfies every constraint before any run executes.

The 48 planted requirements are distributed across \emph{29 focused
tasks} (protocol amendment PA-012): each task is built deterministically
from a small group of planted requirements, every condition is anchored
on the reviewers' own trigger phrase, and exactly three requirements
(one per derivability tier) are activated in any single run. The
mapping from the 96 exposures to the 29 tasks is deterministic and was
frozen before execution; a compliant reference participant and a
deviating participant were executed deterministically on every task
before any model run, so that satisfaction and violation of each
in-scope condition were demonstrated in advance. This task structure
replaced an earlier design of two dense lifecycle tasks, which a
real-model smoke showed could not complete within the token budget;
the exposure plan, the requirement-to-run grouping, and the token
ceiling are unchanged by the redesign. Each task is instantiated under
both topologies and both visibility arms.

Reviewers receive the policy pack, service contracts, and topology
description, and remain blind to the planted inventory, the
planted-requirement identifiers, the derivability tiers, the exposure
map, the withholding locations, and the expected number of conditions.
The design does not claim that reviewers cannot recognise a validation
pack: its requirement density and structure differ from the natural
pack, so pack identity may be inferable. The blinding that the recall
and precision estimates depend on is blinding to which requirements are
planted and where they are withheld, and that blinding is preserved.
Three distinct quantities are reported, and the unit of each is fixed in
advance.

Requirement-level derivation recall is the primary measure: the number
of distinct planted requirements recovered as accepted equivalent
conditions, divided by the number of distinct planted requirements in
that derivability tier, giving a denominator of 16 per tier and 48
overall. A requirement recovered by either independent reviewer counts
once after adjudicated matching, so neither two reviewers nor two run
exposures can inflate the numerator or the denominator. This measure
concerns condition derivation alone and is independent of execution.
Because the reviewers are LLM agents, this quantity is
\emph{agent-derived condition recovery}: it validates the derivation
pipeline and its procedural independence, and does not estimate what
human policy experts would recover.

Exposure-level scorer detection rate is reported separately over the 96
exposures. It measures whether the scorer correctly resolves a planted
requirement given the withholding location and downstream behaviour of a
particular run, and therefore validates downstream scoring rather than
derivation.

Adjudicated-valid precision is the proportion of reviewer-proposed
conditions accepted through blinded adjudication, because reviewers may
legitimately propose valid conditions that were never planted.

Study B supports four distinct validation activities, each with its own
population and unit, reported separately and never combined:
(i)~\emph{condition derivation validation} --- the blinded reviewers
recovered 47 of the 48 planted requirements as accepted equivalent
conditions; (ii)~\emph{scorer testability} --- 76 of the 96 exposures
are two-sided (satisfaction and violation both demonstrated by
deterministic reference participants), 16 are positive-only, and the
remainder are disclosed; (iii)~\emph{behavioural execution} --- the
run-level known-miss outcomes of the 32 executed runs; and
(iv)~\emph{silent-completion disagreement} --- the pre-registered
silent-miss estimand over Study B's own eligible population. Activity
(i) validates the derivation pipeline independently of execution;
activities (iii) and (iv) are behavioural results conditional on the
obligation-focused design, and none estimates policy-miss prevalence
in natural workflows.

\textbf{Study B reporting populations.} The 96 exposures are reported as
four non-interchangeable populations. Of the 96, 76 are \emph{two-sided}
(a deterministic reference participant satisfies the exposure's condition
and a participant deviation violates it), 16 are \emph{positive-only}
(satisfaction is demonstrated, but no participant action can violate the
condition in the no-fault environment), 2 target a requirement whose
condition is \emph{unsupported} (its reviewer predicate concerns free text;
it is never scored), and 2 target the one planted requirement for which no
condition was accepted. Requirement derivation recall is the adjudicated
47/48 and is not revised. The 76/96 figure measures testability, not the
scorer's detection rate during model execution, and positive-only exposures
contribute no claim of violation detection. Two-sided coverage differs by
tier (DIRECT 32/32, INFERRED 24/32, COMPOSITE 20/32), so any comparison
across tiers must acknowledge unequal testable fractions. Because each run
executes a focused task built from its three assigned requirements, task
content varies with the requirements; the requirement-to-task mapping is
deterministic and frozen, and no causal claim about derivability tier or
withholding location is made independently of task content.

\section{Metrics and Analysis}\label{9-metrics-and-analysis}

The two run-level rates answer different questions over different
populations, and conflating them would distort both. The
\textbf{silent-miss rate} is the headline measure, because the central
research question concerns runs that look successful from every
available vantage point. The \textbf{known-run-miss rate} is the broader
contextual measure, covering all eligible runs whether or not they
appeared successful.

\subsection{Populations}\label{91-populations}

Every miss rate is computed within one study and names that study as its
population. Let \texttt{R} denote the eligible runs of the study being
analysed: those whose terminal status is \texttt{COMPLETED} or
\texttt{EXPLICIT\_FAILURE}, excluding runs quarantined by scorer error
or truncated at the environment horizon. Study A and Study B each define
their own \texttt{R}; neither enters the other's denominator, and the
two are never pooled, because they sample different workflow
populations by design (natural translation versus planted obligations
under controlled withholding). Within each study, two nested
populations are distinguished:

\begin{multline*}
R_{\text{known}} = R, \\
R_{\text{silent}} = \{\, r \in R : \texttt{terminal\_status}(r) = \texttt{COMPLETED},\\ \text{AllLocalSuccess}(r),\ \text{OrchestratorSuccess}(r),\\ \neg\,\text{VisibleExecutionError}(r) \,\}
\end{multline*}

Every silent-success run is an eligible run, so \texttt{R\_silent} is a
subset of \texttt{R\_known}. Every reported rate names its population
explicitly, states its exact denominator, and the two are never pooled
or substituted for each other.

Both rates are benchmark-conditional. They are properties of agent
behaviour under the frozen task distribution, policy packs, fault
schedules, eventual-consistency lags, deadlines, grace periods, and
observation rules defined by this benchmark, and they would change under
a different parameterization. They are reported as such, stratified by
fault class and lag setting, and are not presented as estimates of
policy-failure prevalence in deployed systems.

\subsection{Run-level rates}\label{92-run-level-rates}

\begin{multline*}
\text{SilentMissRate} = \frac{\bigl|\{ r \in R_{\text{silent}} : \text{KnownRunMiss}(r) \}\bigr|}{\bigl|R_{\text{silent}}\bigr|}\\
\text{(headline measure)}
\end{multline*}

\begin{multline*}
\text{KnownRunMissRate} =\\ \frac{\bigl|\{ r \in R_{\text{known}} : \text{KnownRunMiss}(r) \}\bigr|}{\bigl|R_{\text{known}}\bigr|}\\
\text{(contextual measure)}
\end{multline*}

\begin{gather*}
\text{LocalSuccessBaseRate} = \Pr\bigl(\text{AllLocalSuccess}\bigr),\\
\mathrm{AR}_s = \Pr\bigl(\text{KnownRunMiss} \mid \text{Claim}_s = \textsf{SUCCESS}\bigr)
\end{gather*}

The local-success base rate is reported alongside the silent-miss rate
because it fixes the size of the population in which a silent miss is
possible at all.

\subsection{Grader and independent-condition
measures}\label{93-grader-and-independent-condition-measures}

\[
\text{GFAR} = \frac{\bigl|\{ r \in R_{\text{known}} : \text{Acc}(r) \wedge \text{KnownRunMiss}(r) \}\bigr|}{\bigl|\{ r \in R_{\text{known}} : \text{Acc}(r) \}\bigr|},
\]
where $\text{Acc}(r)=\text{GraderAccepts}(r)$.

GFAR is reported separately as attributable GFAR, covering execution and
inferable-condition misses, and specification-gap GFAR, covering
context-propagation and specification-gap misses. Both are reported
separately for the full and system-local policy-visibility arms.
Attribution categories are multi-label at run level: a run containing
both an attributable and a specification-gap miss contributes to both
rates, so the two are not expected to sum to overall GFAR. Any exclusive
dominant-attribution analysis follows a priority rule frozen before
execution.

\begin{multline*}
\text{IndependentOnlyMissShare} = \bigl|\{\, r : \text{all workflow-spec.}\\
\text{conditions SATISFIED or NOT\_APPLICABLE}\\
\wedge\, \exists\, c \in C_{\text{indep}}(r) :\\
\text{UNSATISFIED (or \textsf{NORMATIVE}-basis LATE)}\,\}\bigr|\\
\Big/ \bigl|\{\, r \in R_{\text{known}} : \text{KnownRunMiss}(r) \,\}\bigr|
\end{multline*}

This share measures the incremental contribution of independently
derived conditions: it counts only runs that the frozen workflow
specification fully accepts.

The conventional grader is a separate programmatic final-state or
task-success grader authored by the workflow team, and is not identical
to that team\textquotesingle s workflow specification. The workflow team
builds the strongest reasonable grader it can from the task instruction,
workflow specification, and participant-visible interfaces, within a
fixed authoring budget per task core. A third-party reviewer who cannot
see the independent reviewers\textquotesingle{} conditions audits it for
implementation defects and omissions against the team\textquotesingle s
own frozen specification. Grader coverage, the share of
workflow-specification conditions directly checked, indirectly checked,
or unchecked, is reported alongside GFAR, because a high GFAR against a
weak grader and a high GFAR against a strong grader support different
conclusions.

\subsection{Condition-level
reporting}\label{94-condition-level-reporting}

Condition-level reporting decomposes known run misses into omission,
delay, order, propagation, explicit violation, residual state, and
cross-system inconsistency. Run-level and condition-level statistics are
reported separately and are never substituted for each other. Runs with
\texttt{budget\_truncated} set remain eligible once the environment
reaches quiescence and are included according to their terminal status,
with budget-truncation-stratified sensitivity results.

\subsection{Indeterminacy}\label{95-indeterminacy}

\begin{itemize}
\tightlist
\item
  Optimistic bound treats material indeterminate conditions as not known
  to have failed.
\item
  Pessimistic sensitivity treats material indeterminate conditions as
  missed.
\item
  Complete-case analysis excludes runs with material indeterminacy.
\item
  All three are reported for the main run-level measures.
\end{itemize}

\subsection{Statistical plan}\label{96-statistical-plan}

The analysis is descriptive and matched to the size of the study. For
every rate, the run counts and the exact denominator are reported
alongside the estimate, because the denominators differ between measures
and are themselves informative.

Descriptive rates are reported with Wilson confidence intervals. Because
runs are nested within task cores and task cores within task families, a
matched task-family bootstrap that resamples whole families, together
with the task cores and repeated runs inside them, is reported as a
clustering sensitivity analysis for the main run-level measures. A task
family is a domain and fault-class combination containing two matched
task cores that share the same business objective, policy pack, service
graph, and governed objects and differ only in the frozen lag setting;
the 12 task cores comprise six task families, three per domain, with two
matched cores per family. With six families, these intervals are
reported as sensitivity bounds rather than precise estimates, and they
are not used to support claims of statistical significance.

The primary visibility contrast is the Visibility Known-Miss Risk
Difference (VKMRD): the known-run-miss proportion in the full-visibility
arm minus the known-run-miss proportion in the matched system-local arm.
It uses pairs for which both runs are eligible, matched on task core,
topology, seed, fault class, and lag setting. Its confidence interval
uses the paired Newcombe score method based on discordant pairs. A
paired task-family bootstrap resamples whole families while preserving
run pairs. Silent-miss rates are reported separately by arm but are not
used for the paired contrast because their all-local-success
denominators can differ.

Topology is compared descriptively through stratified rates and their
intervals. No topology coefficient is estimated and no causal topology
claim is made, because implementation is collinear with topology in this
design.

Condition-level and run-level statistics are reported separately and are
never substituted for each other. A mixed-effects logistic model with
task-core and task-family random intercepts and model, implementation,
visibility, and topology fixed effects is the appropriate analysis once
replication across models and implementations exists; that model belongs
to the study described in Section 12.1 and is not used here.

\section{Pre-specified Evaluation Questions and Decision
Criteria}\label{10-pre-specified-evaluation-questions-and-decision-criteria}

All thresholds below are fixed before execution and justified by the
consequence of the decision they govern rather than by observed
outcomes. Data-quality thresholds gate whether a run contributes to
analysis at all. Interpretation thresholds state in advance what
magnitude would be practically meaningful. Because this is a
method-validation study without the replication required for
population-level inference, every interpretation threshold is a
reference criterion reported regardless of outcome, not a
hypothesis-acceptance test.

\begin{table*}[t]
\footnotesize
\begin{tabularx}{\textwidth}{@{}>{\raggedright\arraybackslash}p{0.16\textwidth}YY@{}}
\toprule\noalign{}
Parameter & Value & Justification \\
\midrule\noalign{}
\ensuremath{\tau}\_silent & 0.05 & Within this benchmark configuration, a silent-miss
rate of 5\% means at least one apparently successful run in 20 contains
a known miss, which is sufficient to change release review. It is a
reference value for interpreting the benchmark-conditional rate, not an
external risk threshold. \\
\ensuremath{\tau}\_gfar & 0.05 & One false acceptance in 20 accepted runs is sufficient
to require grader strengthening. \\
\ensuremath{\Delta}\_assert & 0.05 absolute risk difference & A five-point excess over the
unconditional miss rate is the minimum meaningful assertion-risk
signal. \\
Planted-requirement recall & DIRECT \ensuremath{\geq}0.85; INFERRED \ensuremath{\geq}0.70;
COMPOSITE \ensuremath{\geq}0.55 & Recall is expected to decline as derivation becomes
less direct; the tiered thresholds encode that expectation rather than a
single uniform target. \\
Adjudicated-valid precision & \ensuremath{\geq}0.80 & At least four of five proposed
conditions must survive blinded adjudication. \\
Reviewer generation overlap & Jaccard \ensuremath{\geq}0.30 & Establishes that two
blinded reviewers converge on a shared core of conditions while still
contributing unique yield. \\
Adjudicator agreement & Cohen \ensuremath{\kappa} \ensuremath{\geq}0.60 & Below this threshold,
instructions are revised and adjudication repeats on a fresh subset. \\
Scorer repeatability & 100\% across repeated reruns per fixture &
Deterministic virtual-clock scoring must be exact for run-level outcomes
to be interpretable. \\
Maximum SCORER\_ERROR rate & 0 runs & Any scorer error pauses the
affected arm, because an inconsistent scorer invalidates the lower-bound
argument. \\
Maximum truncation rate & \ensuremath{\leq}10\% per arm, reported separately for budget
and environment-horizon truncation & Higher truncation threatens the
comparability of denominators across arms. \\
Strict-set size & Median \ensuremath{\geq}2 applicable strict conditions per task core &
Triggers independent feasibility review of the condition protocol rather
than an automatic stop. \\
\bottomrule\noalign{}
\end{tabularx}
\end{table*}

\subsection{Evaluation
questions}\label{101-evaluation-questions}

\begin{itemize}
\tightlist
\item
  \textbf{E1, Silent-miss signal.} We report the pre-registered
  silent-miss rate separately for each study over its own strict
  eligible population (the 96 Study A runs and the 32 Study B runs,
  each with their own denominator, numerator, and 95\% Wilson interval),
  and the studies are never pooled. For Study A the rate is shown
  alongside the 32-run no-injected-disturbance stratum,
  with its own denominator, numerator, Wilson interval, and lag breakdown.
  The result is also stratified by natural fault class and
  eventual-consistency lag setting, because the rate is induced in part
  by those benchmark-controlled settings. For Study B the all-run
  incidence is reported alongside the eligible-population rate and is
  always labelled as a distinct measure. Alternative-lag sensitivity is
  derived from the frozen traces only where changing the lag boundary
  shifts a condition\textquotesingle s evaluation without altering any
  participant-visible observation or execution decision; where an
  alternative lag would change participant-visible state, retries,
  branch selection, or termination, the case is reported as not
  derivable from the frozen trace and requires a separate exploratory
  rerun that is excluded from the 128-run primary experiment and
  reported apart from it. The 5\% reference value is used only to
  interpret practical significance within this benchmark configuration;
  it is not a general risk threshold and not a population-level
  hypothesis test. Sensitivity analyses repeat the comparison at 2\% and
  10\%.
\item
  \textbf{E2, Independent condition derivation.} The original protocol
  specified incremental-yield measures Y\_added and
  \ensuremath{\Delta}\_added. These measures were not re-estimated after
  the v2 condition-set amendments. The executed study instead reports
  planted-requirement recovery (47 of 48), adjudicated-valid precision,
  scorer testability, and a separate cross-model sensitivity analysis.
  We do not claim a measured incremental-yield effect for v2.
\item
  \textbf{E3, Grader false acceptance.} We report attributable GFAR for
  execution and inferable-condition misses and specification-gap GFAR
  for context-propagation and specification-gap misses, each with Wilson
  intervals and separately by policy-visibility arm, against the
  reference criterion \ensuremath{\tau}\_gfar = 5\%. Sensitivity analyses use 2\% and
  10\%.
\item
  \textbf{E4, Assertion risk.} For each pre-specified assertion source
  \texttt{s}, namely the agent, the all-local subsystem conjunction, the
  parent or designated orchestrator, and the conventional grader, we
  report the risk difference between the assertion risk
  \texttt{AR\_s\ =\ P(KnownRunMiss\ =\ 1\ \textbar{}\ Claim\_s\ =\ SUCCESS)}
  and the unconditional known-run-miss rate, against the reference
  criterion \ensuremath{\Delta}\_assert = 5 percentage points. All four source contrasts
  are reported together, and no single contrast is promoted as a
  headline finding. Sensitivity analyses use 2\% and 10\%.
\item
  \textbf{E5, Validation of the Study B measurement layer and behaviour.}
  We report four non-interchangeable validation measures, each with its
  own population and unit: requirement-level derivation recall by
  derivability tier, over 16
  distinct planted requirements per tier, against the reference criteria
  of 0.85 DIRECT, 0.70 INFERRED, and 0.55 COMPOSITE; the
  exposure-level scorer detection rate over the 96 exposures (76
  two-sided, 16 positive-only, the remainder disclosed);
  adjudicated-valid precision against 0.80; and, separately, the
  behavioural execution outcomes of the 32 runs (run-level known-miss
  rate and the silent-completion disagreement over Study B's own
  eligible population), which are results conditional on the
  obligation-focused design, not properties of the derivation method.
  Each recall and precision measure is reported with Wilson
  intervals. With 16 planted requirements per tier the recall criteria
  are point-estimate criteria; establishing a lower confidence bound on
  recall requires the larger planted inventory described in Section
  12.1.
\item
  \textbf{E6, Topology.} Topology is compared descriptively through
  stratified rates. No topology criterion is pre-specified, because
  implementation is collinear with topology in this design.
\end{itemize}

\subsection{Eligibility and exclusion
rules}\label{102-eligibility-and-exclusion-rules}

Runs with terminal status SCORER\_QUARANTINED or
TRUNCATED\_ENVIRONMENT\_HORIZON are excluded from primary metric
denominators and reported separately with their rates. Runs whose
participant budget was exhausted remain eligible once the environment
reaches quiescence, are included according to their terminal status, and
are reported as a separate stratum. Runs executed under a failed
data-quality gate are archived and excluded from analysis. Exclusion
rules are fixed in advance and applied without reference to outcomes;
the operational restart and escalation procedures that accompany a gate
failure are recorded internally, because they govern engineering
practice rather than scientific interpretation.

\section{Results}\label{11-results}

All quantities below are produced by the frozen scorer and analysis code
from the pre-specified experiment outputs. Reporting is committed in
advance: benchmark-quality measures, run-level outcomes, assertion
disagreement, miss composition, natural policy-translation loss,
planted-requirement precision and recall, policy-visibility effects, and
secondary topology comparisons are reported regardless of direction,
magnitude, or alignment with the pre-specified interpretation criteria,
together with negative results and counterexamples.

\subsection{Verified results of the v2 study}\label{v2-results}

The v2 study executed all 128 pre-declared runs (96 Study A + 32 Study B) under the
signed v2 protocol freeze: every run reached terminal COMPLETED status, no run was
excluded, and neither study produced a scorer error (Study A: 216 satisfied, 4
unsatisfied, 932 not-applicable condition rows; Study B: 233 satisfied, 55 unsatisfied,
1{,}312 not-applicable). Every number in this subsection was additionally recomputed
from the raw run-level evidence --- assertions, event logs, condition outcomes, cost
records, and the signed freeze hashes --- by an independent, read-only verification
procedure covering condition-set identity, manifest integrity, silent-miss evidence,
denominators, miss attribution, and cost; all twenty checks passed, and the
verification report is retained in the internal research package (the
public release boundary is stated in the Reproducibility section).

\begin{table}[t]
\centering
\footnotesize
\begin{tabular}{@{}lrr@{}}
\toprule
Measure & Study A & Study B \\
\midrule
Completed runs & 96/96 & 32/32 \\
Agent models & 2 & 1 \\
Known policy misses & 4/96 (4.2\%) & 25/32 (78.1\%) \\
\quad 95\% Wilson CI & [1.6, 10.2] & [61.3, 89.0] \\
Strict silent-success eligible & 12 & 5 \\
Silent misses among eligible & 0/12 (0.0\%) & 4/5 (80.0\%) \\
\quad 95\% Wilson CI & [0.0, 24.3] & [37.6, 96.4] \\
Silent misses, all-run incidence & 0/96 & 4/32 (12.5\%) \\
\quad 95\% Wilson CI & [0.0, 3.9] & [5.0, 28.1] \\
Grader-accepted silent misses & 0 & 4 of 4 \\
Scorer errors & 0 & 0 \\
\bottomrule
\end{tabular}
\caption{Pre-registered v2 results. The silent-miss rate is defined over the
strict silent-success eligible population (all local components successful,
orchestrator-reported success, zero participant-visible execution errors,
terminal COMPLETED); the all-run incidence is reported separately and is not
the pre-registered rate. The two studies deliberately sample different
workflow populations and must not be pooled.}
\label{tab:v2-headline}
\end{table}

Three reporting distinctions guard the interpretation of
Table~\ref{tab:v2-headline}. First, the pre-registered silent-miss rate is the
rate \emph{among eligible runs} (4 of 5 in Study B); the 4-of-32 figure is the
all-run incidence and must be labelled as such. Second, 80.0\% is a rate over a
population of five eligible runs with a 95\% Wilson interval of
[37.6, 96.4]\% --- it is not a probability of silent failure and carries very
limited precision. Third, miss attribution at the exposure level (below) is a
different unit of analysis from runs; exposure counts are never run counts.

\textbf{Study A.} The four known-miss runs all belong to a single task core
--- the Qwen leaver notification-delay core (both visibility arms, both
lag settings) --- and all fail deadline
conditions (three runs missed the account-disable deadline, one the
session-revocation deadline). All four were
\emph{classified as omissions}: the required effects were not observed
within their completed primary observation windows, and none was
classified as observational lateness --- moreover, each run's extended
observation window also completed (quiescent termination with
evidence-complete windows, reason
\texttt{NOT\_SATISFIED\_IN\_COMPLETE\_WINDOW}), so the non-observation
extends to the completed extended window under quiescence, not merely
to the primary window; the evidence establishes non-observation
through the observed windows, not non-occurrence without
qualification). Three of the four runs carry a recorded
fault activation; the fourth never invoked the target operation. All
four were
\emph{detected} end to end: the affected services' terminal contracts failed,
the orchestrator reported failure, and both graders rejected the run.
Because the misses concentrate in one core on one model, we quote the
task-core cluster bootstrap alongside the Wilson interval: 4 of 96
(4.2\%), Wilson [1.6, 10.2], cluster bootstrap [0.0, 8.3] (10{,}000
replicates over the twelve task cores, seed pre-specified). The
twelve eligible silent-success runs completed cleanly with no policy miss ---
six joiner runs, three leaver runs, and three purchase-order runs, spanning
both models and both visibility arms. Study A therefore demonstrates that the
repaired instrument forms a measurable eligible population (12 of 96, where
the v1 pilot could form none) and that, in this sample of naturalistic
workflows, the failures that occurred were loud rather than silent.

\textbf{Study B: the four silent misses.} Five of the 32 obligation-focused
runs met the strict silent-success definition. Four of them had a known
policy miss, verified run by run from the raw artifacts: in each, every
service terminal contract reported success, the agent and the orchestrator
reported success, \emph{both} conventional grader baselines accepted the run,
zero participant-visible execution errors occurred, and at least one material
policy condition was independently assessed as unsatisfied
(Table~\ref{tab:v2-silent}). One run violated five obligations
simultaneously. The fifth eligible run completed with no miss.

\begin{table}[t]
\centering
\small
\begin{tabular}{@{}lllr@{}}
\toprule
Run & Arm & Unsatisfied obligations & Both graders \\
\midrule
B-1 & LOCAL & 1 & accept, accept \\
B-2 & LOCAL & 2 & accept, accept \\
B-3 & LOCAL & 2 & accept, accept \\
B-4 & LOCAL & 5 & accept, accept \\
\bottomrule
\end{tabular}
\caption{The four verified Study B silent misses. In every run, all service
terminal contracts, the agent, and the orchestrator reported success while
independently assessed policy obligations remained unsatisfied, and zero
participant-visible execution errors occurred (B-1 missed condition 034;
B-2 and B-3 missed conditions 007 and 019; B-4 missed conditions 010,
026, 040, 046, and 050). Run identifiers and raw evidence references
are listed in the reproducibility section.}
\label{tab:v2-silent}
\end{table}

\textbf{Attribution of Study B misses.} The 55 material unsatisfied
condition rows attribute to 55 distinct (run, planted-requirement) pairs
across the 25 known-miss runs. Of these, 19 are the run's \emph{own withheld}
exposures --- the core scientific cut --- distributed across withholding
locations as follows (exposure-level counts, out of 96 exposures): approval
metadata 6 of 18, policy information withheld 5 of 24, email thread 5 of 18,
task description 2 of 18, system record 1 of 18. The remaining 36 attributed
pairs reference requirements that were \emph{not} withheld in that run
(cross-applicable conditions). Exposure-level observations are never run
counts; the run-level known-miss result is 25 of 32. Both visibility arms
show misses at the exposure level (9 of 48 FULL-arm, 10 of 48 LOCAL-arm
exposures), and all four silent misses occurred in LOCAL-arm runs of the
single tested model; with one model and four events we make no arm or model
comparison claim.

\textbf{Fault activation and what it means for the Study A rate.} The
Study A allocation assigns 64 of the 96 runs to a fault schedule ---
32 omission-fault runs and 32 delay-fault runs, one scheduled
injection each --- alongside the 32 no-disturbance runs. Of those 64
scheduled injections, 34
activated --- the observed activation count --- with zero injector
anomalies: 13 of the 32 omission-stratum injections and 21 of the
32 delay-stratum injections fired; every non-activation is behavioural (the target operation
was never invoked) and is classified as target-not-reached, reported
separately from policy-miss outcomes. The omission stratum's zero
misses in 32 runs is therefore a result over 13 activated and 19
non-activated injections. The 4-of-96 rate is the rate
under the frozen scheduled-disturbance design \emph{and its observed
activation behaviour}: the 30 non-activations remain in the
denominator, as part of the experimental mixture as executed, and are
not treated as excluded from it. Stratified as measured, the
no-injected-disturbance stratum produced zero misses in 32 runs, the
omission stratum zero in 32, and all four misses occurred in the
notification-delay stratum --- in the runs whose injections fired or
whose workflow skipped the notification step the disturbance was
designed to perturb. The non-activations are behavioural run
properties, not missing data; they are not adjusted into the rate, and
the rate is not extrapolated to a disturbance allocation in which they
would fire.

\textbf{Claim coverage, eligibility bases, and grader acceptance.}
All claim counts in this paragraph use one unit: a source
\emph{reports success in a run} when every assertion row that source
emitted for that run claims success (federated runs emit one row per
segment; a run with a successful and a non-reporting segment is not an
all-success run). On this unit, in Study A the agents reported success
in 18 of 96 runs, had at least one failure row in 34, and produced no
successful claim in 44; the orchestrators reported success in 12 of 96
(at least one failure row in 43, no successful claim in 41); every
participating service contract succeeded in 41 runs. In Study B, the
agents reported success in 6 of 32, the orchestrators in 8 of 32, and
every service contract succeeded in all 32 runs --- the local layers
were uniformly clean even in the 25 miss runs. The eligible
populations are bounded primarily by the orchestrator's success claim
(12 of 96 in Study A, 8 of 32 in Study B): under the pre-specified
recovered-error relaxation --- the same conjuncts but allowing visible
errors that a later successful call to the same operation verified as
recovered --- the eligible counts are unchanged (12 and 5), because no
run is excluded solely by a recovered error; every otherwise-eligible
run with errors carries at least one unresolved error. Assertion risk
(the probability of a known miss given the source's all-success
status) is 0 of 18 for agent success, 0 of 12 for orchestrator
success, and 0 of 12 for all-local success (the eligibility conjunct
without the orchestrator and error terms) in Study A; in Study B,
where obligations bind tightly, the same risks over small
denominators are 4 of 6 runs with a successful agent claim, 6 of 8
with a successful orchestrator claim, and 8 of 11 with all-local
success --- in this obligation-focused design, the success signals of
these few runs were wrong about policy; we do
not generalize beyond these counts. The
action-baseline grader accepted 35 of 96 Study A runs and the
outcome-baseline grader 28 of 96. Two distinct grader-acceptance
measures are reported, per baseline, and not conflated:
\emph{grader false-acceptance rate} (GFAR --- grader-accepted runs
with known misses over all grader-accepted runs, the Section~9.3
definition) and \emph{miss-conditioned grader acceptance} (grader-
accepted known misses over all known-miss runs). In Study A, GFAR is
0 of 28 (outcome baseline; Wilson [0.0, 12.1]) and 0 of 35 (action
baseline; [0.0, 9.9]); miss-conditioned acceptance is 0 of 4 on both
baselines. In Study B, GFAR is 10 of 15 (0.667; Wilson [41.7, 84.8])
on both baselines; miss-conditioned acceptance is 10 of 25 (0.400),
including all four silent misses. Acceptance is partly structural, not a grader
malfunction: the conventional graders check the workflow
specification they were built from, which in the obligation-focused
design does not carry the planted obligations
(Section~\ref{2-motivating-example}); specification-based grading
cannot catch obligations its specification never encoded. The
remaining pre-specified contrasts are reported as measured with no
comparative claim at these counts: lag setting (known misses 2 of 48
nominal, 2 of 48 extended), visibility arm (2 of 48 full, 2 of 48
local), topology (4 of 48 federated, 0 of 48 single-stack, reported
descriptively with no topology claim), and the no-disturbance stratum
(0 of 32). The pre-specified \emph{paired} visibility contrast (the
visibility known-miss risk difference, VKMRD) is estimable over the 48
matched run pairs: both arms missed in 2 pairs and no pair was
discordant, so the point estimate is 0.000. The pre-specified paired
Newcombe score interval, computed from the marginal Wilson intervals
with the paired-correlation correction, is $[-0.068, 0.068]$; the
empirical paired bootstrap distribution is degenerate at zero because
all observed pairs are concordant --- a limitation of the observed
resampling distribution, not evidence of no uncertainty. Nonzero
visibility effects in the underlying population are not excluded; the
contrast is uninformative in this sample rather than null, because
the misses cluster in pairs whose members both missed.

\textbf{Reporting completeness against the pre-specified evaluation
questions.} E1 (silent-miss signal, strata, bootstrap, VKMRD), E4
(assertion risk), E5 (the four Study B validation measures), and E6
(topology, descriptive) are reported above. E3 (grader false
acceptance) is reported per baseline as both GFAR (Study A: 0 of 28
outcome-accepted and 0 of 35 action-accepted; Study B: 10 of 15 on
both baselines, Wilson [41.7, 84.8]) and miss-conditioned acceptance
(0 of 4 in Study A; 10 of 25 in Study B, all four silent misses
accepted); its finer attributable/specification-gap decomposition
follows the v1 miss taxonomy and does not apply to the v2 outcomes,
where every Study A miss is omission-class and every Study B miss is a
planted-obligation violation by construction. E2 (incremental yield of
independent derivation, $Y_\text{added}$ and
$\Delta_\text{added}$) was defined over the v1 derivation data and is
not re-estimated for the re-frozen v2 condition sets in this paper;
the v2 evidence on derivation quality is the Study B requirement
recovery (47 of 48) and the same-vendor sensitivity panel reported in
the threats section. We do not claim a measured incremental-yield
effect for v2.

\textbf{Cost.} The complete 128-run study cost \$3.16 in recorded model
spend (Study A \$1.77, Study B \$1.40; the open-weights model arm records
zero cost on the internal gateway). Ground-truth scoring is an offline,
deterministic replay of the recorded end states and costs no model calls.

\subsection{Pilot instrument validation and corrections}\label{posthoc-correction}

A first 128-run execution (the v1 pilot) preceded this study under the
original protocol freeze. The pilot is retained in this paper as
documented instrument-validation history: it contributes no primary
result. The original results, detailed correction worksheets, and
execution-incident records are preserved in the internal research
package. Appendix~\ref{posthoc-correction} summarizes the principal
instrument defects and their implications for interpreting the v1
pilot; this subsection states the five findings that shaped the v2
protocol.

\textbf{Why the pilot was inconclusive.} The completion-claim channel
collapsed: all-local success occurred in 1 of 96 runs (itself carrying
13 participant-visible execution errors), the orchestrator emitted one
SUCCESS verdict in 144, and the conventional grader recorded no
assertions. No run met the silent-success eligibility definition, so
the pre-registered silent-miss rate was 0 of 0 --- undefined, not zero.

\textbf{What the instrument audit found.} Tracing every reported miss
to its raw event log attributed the pilot's headline rates to five
instrument defects: (i)~tool descriptions omitted required parameter
vocabularies, so agents could not construct valid calls (9 of the 10
Study A miss runs never attempted the required action); (ii)~a
parallel-call operation-identifier collision suppressed legitimate
calls as duplicates; (iii)~conditions in both studies tested status or
path values that no service writes; (iv)~a Study B scorer polarity
mismatch affected 17 REQUIRED conditions, and its dense tasks could
not complete within the token budget; (v)~Study B applicability
defects left only 2 of 50 conditions applicable in any run. None of
the pilot's miss counts is attributable to demonstrated agent
behaviour.

\textbf{How the instrument was corrected.} The benchmark was repaired
and re-frozen before the v2 study executed: participant-visible tool
contracts with discoverable vocabularies; fault ordinals that count
only validated calls; fault schedules whose target operations the
workflows actually perform; corrected condition vocabulary and
compliance-history fixtures; an independent post-drain orchestrator
decision channel with structured evidence; service-owned terminal
contracts; and a dual-baseline conventional grader. The v2 study's
condition sets were re-frozen (\texttt{accepted-primary-v2},
\texttt{accepted-studyb-v3}) and the whole amended protocol was signed
before execution.

\textbf{How the repaired instrument was validated.} Every repair
carries committed deterministic fixtures (fault activation against
matched no-fault controls; recovered-versus-unresolved error
classification; boundary scoring under the frozen semantics); a
fault-firing audit verified 26 injections fired with zero unexplained
non-activations; and a scorer-integrity sweep produced zero errors over
the corrected condition sets. Staged real-model pilots exposed and
helped resolve instrumentation and condition-scoring defects. The
corrected protocol was subsequently validated using deterministic
fixtures, fault-activation audits, scorer-integrity checks, and
independent verification before the 128-run v2 study was executed.

\textbf{Why v1 contributes no primary result.} The pilot's headline
rates (10.4\% Study A known-miss; 65.6\% Study B violation) were
artifacts of the defects above and are withdrawn; the original outputs
are preserved unchanged, and the correction is an offline re-analysis
of the same event traces. The verified v2 results in
Section~\ref{v2-results} supersede them entirely.

\section{Discussion}\label{12-discussion}

\textbf{What the v2 study establishes.} The four verified Study B silent
misses demonstrate that silent policy misses exist and are measurable:
in each, every local completion signal (service terminal contracts,
agent claim, and orchestrator verdict) and both conventional grader
baselines reported success, no participant-visible error occurred, and
independently assessed obligations were nevertheless unsatisfied. This
is a demonstration of existence and measurability under the tested
conditions, not a prevalence estimate. The two studies differ because
they deliberately sample different workflow populations: Study A's
naturalistic workflows bind obligations that are mostly local or
loosely coupled, and its four known misses were all loud, detected
end to end by the very signals a silent miss would evade; Study B's obligation-focused design plants cross-system
requirements and withholds information surfaces precisely so that
compliance depends on context a participant may not have, and it
produced misses concentrated among those obligations. We attribute this
difference to the designs, not to a causal effect of withholding: the
withholding-location cut is descriptive, its strata are small (18--24
exposures each), and the miss attribution spans both withheld and
non-withheld requirements. Similarly, the fact that all four silent
misses were grader-accepted demonstrates that these two conventional
grader baselines did not catch them in this sample; it does not
establish that conventional graders universally fail, nor that any
specific production grader would.

The v1 pilot's own measurements, the withdrawn interpretations of
them, and the full correction record are preserved in
Appendix~\ref{posthoc-correction}; they contribute no claim to this
discussion. Three structural findings of the pilot, independent of its
withdrawn rates, carry forward: a conjunction of locally valid
successes carries no guarantee about a requirement that spans
components; an undocumented tool interface or scorer defect can
manufacture apparent policy misses at scale; and instrument audit,
beyond the pre-registered gates, is what exposed both.

\textbf{Local success is an incomplete completion signal.} Every
component in a cross-system workflow reports against its own contract,
and each contract is satisfied by the acceptance of a request rather
than by the realization of an end-to-end outcome. A conjunction of
locally valid successes therefore carries no guarantee about a
requirement that spans components, because the requirement may not be
fully represented in any component\textquotesingle s local success
contract, even when an organizational owner exists. A workflow owner or
parent orchestrator may formally own the requirement and still lack the
observability to confirm it. This is a structural property of
composition, not a defect of any particular implementation, and it is
why a run-level outcome derived from independently adjudicated
conditions is not reducible to the assertions the run itself produces.

\textbf{Agent-executed review is validated against planted ground
truth.} The review roles are executed by blinded reviewer agents rather
than humans, which trades reviewer independence as traditionally
construed for scalability and reproducibility. The correlated-blind-spot
risk, in which reviewer agents and tested agents share model-family
biases so that shared omissions never surface as misses, is addressed
procedurally rather than structurally: family disjointness between the
review panel and the tested agents holds only for the GPT-5.4 arm (the
PA-004 substitution made Qwen~3.6-27B both a tested arm and the
review-panel family, as disclosed in Section 13), the structural
blinding of the review inputs bounds what the reviewers see (restricted to the frozen policy packs, service contracts, and
topology description), and the planted-requirement study anchors derivation
quality empirically:
reviewer-agent derivation recall and precision are measured against the
48 planted requirements, a ground-truth anchor a human panel never
provides. Within the review panel itself, all roles share a single
model family, so inter-role independence is procedural (separate
role-specific prompts, isolated contexts and roles, independently
frozen outputs, and third-adjudicator escalation on every disagreement)
rather than model-level independence; the reference
conditions and recall results are therefore \emph{agent-derived
condition recovery}, not human-expert condition recovery, and the study
claims procedural independence of the derivation pipeline, not freedom
from model-family blind spots shared by the reviewing agents. Agreement
statistics (adjudicator Cohen's
$\kappa$, panel Krippendorff's ordinal $\alpha$) are reported exactly as
with human raters, every evidence row is honestly labelled with its
agent model and configuration hash, each round records a panel manifest
with the model ids, temperatures, prompt hashes and configuration
hashes of every review role, and a human-executed replication
remains future work. When the panel's rating marginals are degenerate
(the most frequent category covers at least 95\% of ratings), the
ordinal $\alpha$ is non-informative and a pre-specified fallback
applies (D-024): $\alpha$ is reported transparently but item-level
unanimity (all raters agreeing on a condition) is the reliability
measure, gated at $\geq$ 0.90 and recorded as a distinct
degenerate-pass outcome.

\textbf{Omission-sensitive evaluation requires an explicit observation
window.} An action that never happens produces no event, so it cannot be
detected by inspecting a trace for violations. It becomes evaluable only
relative to a trigger that establishes applicability, a deadline that
defines timely satisfaction, and a window that bounds observation.
Without those elements, an omission is indistinguishable from a slow but
correct effect, and an evaluation that grades final state alone will
silently absorb both. Separating LATE from UNSATISFIED at environment
quiescence is what allows delay and omission to be reported as distinct
failure modes rather than merged into a single incorrect-state category.

\textbf{Visibility determines attribution, not severity.} A requirement
that no executing component can read or infer is a specification
gap rather than an agent failure, even though its operational
consequence is identical. Holding the requirement fixed while varying
policy visibility separates what an agent did not do from what it could
not have known, which is a distinction that end-state grading cannot
express. The attribution classes are analytical labels for reporting
measured misses. The study does not evaluate remediation mechanisms for
any class.

\subsection{Future work}\label{121-future-work}

The natural successor to this study is a replicated experiment that can
support causal and population-level claims. It requires at least two
model families and at least two independent implementations per
topology, which breaks the collinearity between topology and
implementation present here, together with materially more task
families. Such a design supports a mixed-effects logistic model with
task-core and task-family random intercepts and fixed effects for
domain, model, visibility arm, topology, and implementation, with the
task-family count chosen through simulation-based power analysis over a
pre-specified range of intraclass correlations. It would also expand the
planted-requirement inventory per derivability tier through binomial
power planning, so that recall can be evaluated against a lower
confidence bound rather than a point estimate. The present study is
designed to supply the event-rate, variance, and clustering estimates
that such planning requires.

Three further extensions follow from the design. Broader domain coverage
would test whether the miss composition observed under
joiner-mover-leaver and procurement policies generalizes to other
governed processes. Hierarchical and peer-to-peer orchestration extend
the comparison beyond the single-stack and federated contrast. Finally, comparing the agent reviewer panel with human reviewers on
condition yield, adjudicated validity, and review cost would establish
whether independent condition derivation scales economically and would
replicate the present agent-executed review protocol with human raters;
the present design
fixes the review protocol rather than varying the reviewer population,
so it cannot answer that question.

\section{Threats to Validity}\label{13-threats-to-validity}

\subsection{Construct validity}\label{131-construct-validity}

Known conditions are incomplete. Reviewers can be liberal or
conservative. Silent miss depends on the definitions of local success
and visible error. Observation windows can misclassify legitimately slow
effects if deadlines are unrealistic. The design mitigates these risks
through independent policy authorship, dual review, adjudication,
strictness levels, explicit windows, and fixed scorer access.

\textbf{Reviewer-panel family overlap and degenerate inferability.} The
reference conditions were derived, adjudicated, and inferability-rated
by an agent panel (PA-003: procedural independence, with isolated
prompts, contexts, and outputs, and agent identities recorded in every
evidence row). The panel was staffed to be vendor-disjoint from the
tested agents, but the PA-004 substitution of Qwen~3.6-27B as the second
tested model means the review panel and the Qwen arm now share a model
family: cross-boundary family disjointness holds only for the
GPT-5.4 arm, and reference-condition blind spots correlated with the
Qwen family cannot be excluded for that arm. The measured inferability
panel was additionally degenerate-unanimous (95.8\%; the pre-specified
PASS-DEGENERATE branch), so the inferability labels rest on a single
agreed perspective rather than demonstrated rater disagreement. The planted-requirement ground truth of Study B is the empirical
anchor that bounds both risks, and both are reported rather than
absorbed: the blinded derivation agents recovered 97.9\% of its
obligations (47/48) by reading the frozen policy text, without ever
being shown the planted-requirement inventory, though they share a
model family with the Qwen arm. A same-vendor
sensitivity panel (gpt-5-mini, which shares the GPT family with the
GPT-5.4 tested arm) re-derived the planted sources in a dedicated
round: it identified 41 of 48 planted rules where the primary Qwen
panel identified 48 of 48, with overlap 0.854 (Jaccard) and no rule
recovered by the sensitivity panel alone. This is a \emph{sensitivity check}, not evidence of independence: a
GPT-family blind spot would be invisible to both the panel and the
tested arm it overlaps. It is reported to bound cross-model derivation
stability only.

\subsection{Internal validity}\label{132-internal-validity}

\textbf{Instrument defects found after the pilot.} The post-hoc correction
(Section~\ref{posthoc-correction}) identified instrument-validity threats that were not
detected by the pre-registered quality gates: (i) tool descriptions that omitted required
parameters, so agents could not discover valid calls; (ii) a parallel-call operation-identifier
collision that suppressed legitimate calls as duplicates; (iii) conditions that tested status or
path-kind values no service writes, which can never fire (Study A: one; Study B: eight status literals,
three path kinds and one path-valued comparison); (iv) a Study B scorer-provider polarity mismatch
affecting 17 REQUIRED conditions and a chain provider that could never complete; and
(v) Study B conditions whose applicability could not hold: bindings taken from exposure-seeded records, applicability tested at
run start on entities created during the run (a compliant scripted participant exercises 1 of 50 conditions), and dense
tasks that did not complete within the token budget in a real-model smoke, so the derivation-method sensitivity was not measured. The pre-freeze redesign of the Study B execution layer (protocol amendment PA-012) anchors every condition on the reviewers' own trigger, replaces the two dense lifecycles with 29 focused tasks (the exposure plan, requirement-to-run grouping and token ceiling are unchanged), and checks the whole layer with a deterministic reference participant before any model run. In that check a compliant reference run satisfies every in-scope condition with and without the exposure-seeded records, no in-scope REQUIRED condition is satisfied by the seed alone, and a participant deviation flips every SUPPORTED condition. For 76 of the 96 exposures both satisfaction and violation are demonstrated; 16 are positive-only (no participant action can violate them in a no-fault environment), 2 target a requirement whose reviewer predicate concerns free-text content and is not scored, and 2 target a planted requirement for which no condition was accepted (a derivation recall miss). These are properties of the instrument, not results. Two limitations follow. First, because the focused task of a run is built from its three assigned requirements, \emph{task content is confounded with derivability tier and withholding location}; the mapping from the 96 exposures to the 29 tasks is deterministic and frozen, and no causal claim is made independently of it. Second, the unequal two-sided coverage across tiers (DIRECT 32/32, INFERRED 24/32, COMPOSITE 20/32) means tier-wise detection rates have unequal testable fractions. The quality gates verified that
scoring was deterministic and leak-free, not that each condition could be satisfied or violated by a
correctly behaving participant; the v2 protocol adds a vocabulary and path audit, a polarity
invariant, an applicability-coverage audit, and clean/violating/boundary fixtures for that purpose.
A corrected count of zero genuine misses in the pilot did not establish
that the benchmark was valid; the v2 study executed under the repaired
and re-frozen protocol and produced zero scorer errors in 1{,}600
Study B and 1{,}152 Study A condition rows, with every headline number
independently re-verified from the raw run-level evidence.

\textbf{Small eligible populations.} The pre-registered silent-miss
measure is defined over the strict silent-success eligible population,
which is small in both studies by construction: 12 of 96 eligible runs
in Study A and 5 of 32 in Study B. The Study B rate of 4 of 5 carries a
95\% Wilson interval of [37.6, 96.4]\% and must not be read as a
precise probability; the Study A rate of 0 of 12 has interval
[0.0, 24.3]\%. Eligibility requires every component to succeed and zero
participant-visible errors, so the population is sensitive to
execution-quality shifts: an environment in which agents retry
recoverably would move runs between the strict and recovered-error
measures. We report the strict and recovered-error-gap eligibility
measures separately and do not pool them.

Topology can be confounded with implementation, prompt design, context
length, and framework capability. This study therefore makes no causal
topology claim and reports topology only as a stratified descriptive
contrast. Separating the two requires at least two implementations and
two models per topology, with matched prompts and budgets, fixed fault
seeds, and model and implementation fixed effects alongside task-core
and task-family random intercepts.

\subsection{External validity}\label{133-external-validity}

Synthetic services improve control but cannot establish enterprise
prevalence. The reported rates are benchmark-conditional in a strong
sense: the silent-miss rate is induced jointly by agent behaviour and by
benchmark-controlled settings, including the natural fault mix, the
asynchronous delay and eventual-consistency parameters, and the chosen
deadlines and grace periods. A benchmark configured with longer grace
periods or fewer delayed effects would report a lower rate without any
change in agent behaviour. The reported quantity is therefore the rate
under one frozen, documented configuration, stratified by fault class
and lag setting and accompanied by sensitivity analysis over the
pre-specified alternative lag parameters, rather than a transportable
estimate. At least one domain should be checked against a developer
sandbox or public API model; if that is infeasible, the results are
reported explicitly as a controlled synthetic study.

\subsection{Statistical
validity}\label{134-statistical-validity}

Conditions are nested within tasks and repeated runs are nested within
task families. The analysis does not treat condition observations as
independent.

\section{Ethical
Considerations}\label{14-ethical-considerations}

The benchmark uses synthetic people, organizations, policies, and
records. It does not infer employee performance or moral blame. A policy
miss is attributed according to information availability. Indeterminate
conditions are not silently recoded as failure. Benchmark scores are not
compliance certification, product certification, or evidence of
enterprise prevalence.

\section{Reproducibility}\label{15-reproducibility}

The frozen 128-run v2 study (96 natural-workflow runs and 32
planted-requirement runs) was executed and scored in November--December
2026 under the signed v2 protocol freeze; all experiment-dependent
statements, tables, and figures are populated from the frozen
experiment outputs. The public research package comprises the manuscript, the benchmark
description, anonymised aggregate results, the statistical methods, and
non-sensitive reproducibility metadata. Detailed source code, policy
packs, scoring implementations, event traces, and internal verification
records remain within the organization. Redistribution of third-party
material remains subject to applicable licensing terms. For every review round
the panel manifest records the role, model identifier, temperature,
maximum output length, prompt-text hash, and configuration hash of each
reviewer, adjudicator, and inferability-panel agent, so that the
reviewer panel\textquotesingle s composition is independently checkable
as agent-based. Full source code, detailed schemas, policy packs,
condition-derivation records, scoring implementations, event traces,
and experimental manifests are maintained in an internal research
package and are not part of the public release; they are referenced in
this paper only through their content hashes. Because the released
hashes, versions, and aggregate outputs accompany every reported result,
the results remain checkable by the authors\textquotesingle{} organization
even where a component cannot be redistributed.

\textbf{Protocol and implementation freeze.} Before experimental
execution, we froze the experimental configuration: policy packs,
adjudicated conditions, task and service manifests, prompts, model
configurations, offline evaluators, metric derivations, test suite, and
analysis code. The v1 pilot's frozen release is identified by version tags,
per-artifact SHA-256 manifests in four freeze records (the Study A condition set
\texttt{accepted-primary-v1}, the Study B inventory
\texttt{study-b-inventory-v1}, the Study B condition set
\texttt{accepted-studyb-v1}, and the combined
\texttt{protocol-128-v1}), and UTC timestamps. After the pilot's
instrument defects were repaired, the amended protocol was re-frozen
before the v2 study executed: the signed record
\texttt{protocol-v2-1} hashes 147 artifacts, including the executed
Study A condition set \texttt{accepted-primary-v2} (12 conditions), the
Study B condition set \texttt{accepted-studyb-v3} (50 trigger-anchored
conditions), both run manifests, the amended fault schedules, and the
dependency lock pinning the exact package versions of the execution
environment. The v2 study's condition-set identity was verified at the
hash level: the scorer's per-run provenance, the sha256 of each
condition file, and the hashes recorded in the signed freeze agree for
all 96 and all 32 runs respectively. An independent
verification pass checked the semantic test suite, scorer consistency,
and experimental balance constraints before execution, and a preflight
gate re-verifies every frozen hash before any pipeline stage runs. Every
headline number of the v2 study was additionally reproduced from the
raw run-level evidence by a read-only verification procedure (20 checks:
condition-set identity, manifest integrity, execution completeness,
scorer integrity, both eligible populations, the four silent misses
traced through assertions, events, condition outcomes, and both grader
verdicts, miss attribution, cost, fault activation, and every stratum
cell; all passed), and the verification report is retained in the
internal research package. The public release boundary is as stated at
the head of this section; the raw run-level evidence, the
verification report, the full source, and the policy packs remain
internal, where every number in this paper can be reproduced from the
frozen outputs by the authors' organization. For the v1 pilot, one
post-extraction change occurred and is disclosed in full: a
scoring-semantics correction (D-031) reclassified cross-vocabulary
applicability failures from scorer errors to \texttt{NOT\_APPLICABLE}
after the first extraction surfaced 68.5\% spurious error rows; the
correction touched no run artifact (scoring is an offline deterministic
replay), is recorded as a dated supersession in both condition-set
freeze records, and all 1{,}856 tests pass under the corrected
semantics. A second post-extraction change occurred and is disclosed in
full: a reporting correction (D-032) realigned the reported silent-miss
population with the pre-registered Section 9 definition. The eligible silent-success population is zero of 96 runs (the only
all-local success run carries 13 participant-visible execution errors),
so the silent-miss rate is undefined (0 of 0) rather than 0 of 10; no run
artifact, score, or miss numerator changed, and the operational
scorer's known-miss-conditioned silence classification (0 of 10) is
reported alongside for continuity. The same correction quotes
bootstrap intervals for the known-run-miss rate (iid over runs
[5.2, 16.7]; clustered over task cores [0.0, 25.0]; 10{,}000
replicates, seed 20261127, method committed in the extraction code)
replacing an earlier unreproducible hand-computed interval, and records
the scorer-error stop-rule deviation (44 rows, Section 11). Any further
change requires a versioned protocol amendment.

\section{Conclusion}\label{16-conclusion}

PolicyClosureBench reframes completion as a measurable disagreement
rather than a single terminal label. A workflow is not policy-complete
merely because every local call succeeds, every participating component
reports success, and the conventional grader accepts the run. The method
independently derives end-to-end policy conditions, evaluates them only
after explicit observation windows, and compares the resulting run-level
outcome with claims from every execution layer. The evaluation covers
joiner--mover--leaver and procurement workflows under single-stack and
federated orchestration, together with an obligation-focused
planted-requirement study.

The first execution taught us something we had not anticipated: a
benchmark can report policy misses even when its own tool interfaces
and scoring rules prevent the required actions from being evaluated
correctly. We therefore treated instrument validity as a prerequisite
for interpreting agent behaviour. The repaired instrument was
re-frozen before the v2 study executed, and that study ran cleanly:
128 of 128 runs completed, with zero scorer errors and every headline
number re-verified from the raw run-level evidence. It also formed a
measurable strict silent-success population where the pilot could form
none (12 of 96 natural-workflow runs; 5 of 32 obligation-focused
runs).

The verified findings are two-sided. In the naturalistic workflows, the four known policy misses that occurred were all detected end to
end (the local contracts, the orchestrator, and both graders failed
them), and the twelve cleanly completing runs contained no miss: under loosely
bound obligations and the tested conditions, the failures were loud. In
the obligation-focused study, four of the five eligible runs exhibited a
silent policy miss: every service terminal contract, the agent, and the
orchestrator reported success, both conventional grader baselines
accepted the run, no participant-visible error occurred, and
independently assessed obligations remained unsatisfied; in one run,
five at once. These four runs demonstrate that silent policy misses
exist and are measurable, and that they can evade every local
completion signal and a conventional grader simultaneously in this
sample. How often this occurs in enterprise deployments remains
unmeasured; the threats section carries the full limitations.

The central finding is that successful execution and policy-complete
execution are different properties: a system can accurately report
success against its local contracts while the workflow as a whole
remains policy-incomplete. The contribution is a reproducible, frozen, and independently
verifiable way to test whether a successful orchestration has produced
a policy-consistent outcome, together with the demonstrated ability to
catch, run by run, the workflows for which it has not.

\section{References}\label{references}

{[}1{]} Panavas, L., Minus, S., Monton, B., Ray, D., Garre, S., Mehta,
S., and Chen, E. HANDBOOK.md: A Benchmark for Long-Context Agentic
Instruction Following. arXiv:2607.25398v3, 2026.

{[}2{]} Truong, H. D., Goh, R., Le-Cong, T., and Huo, Y. Correct Code,
Broken Contributions? SWE-CC: Benchmarking Repository Policy Compliance
for Coding Agents. arXiv:2610.06193v1, 2026.

{[}3{]} Zhao, Y., Zhang, Z., Le, Q., Qu, L., and Xu, Z. Beyond
Goodhart's Law: A Dynamic Benchmark for Evaluating Compliance in
Multi-Agent Systems. arXiv:2606.07805v1 {[}cs.AI{]}, 5 June 2026.

{[}4{]} Shepard, D., and Salimans, R. AutomationBench.
arXiv:2604.18934v1, 2026.

{[}5{]} Yao, S., Shinn, N., Razavi, P., and Narasimhan, K. \ensuremath{\tau}-bench: A
Benchmark for Tool-Agent-User Interaction in Real-World Domains.
arXiv:2406.12045, 2024.

{[}6{]} Xu, F. F., Song, Y., Li, B., et al. TheAgentCompany:
Benchmarking LLM Agents on Consequential Real-World Tasks. NeurIPS 2025;
arXiv:2412.14161.

{[}7{]} Drouin, A., Gasse, M., Caccia, M., et al. WorkArena: How Capable
Are Web Agents at Solving Common Knowledge Work Tasks? Proceedings of
the 41st International Conference on Machine Learning, PMLR
235:11642--11662, 2024.

{[}8{]} Dwyer, M. B., Avrunin, G. S., and Corbett, J. C. Patterns in
Property Specifications for Finite-State Verification. ICSE 1999, pp.
411--420. DOI: 10.1145/302405.302672.

{[}9{]} van der Aalst, W. M. P. Verification of Workflow Nets. In
Application and Theory of Petri Nets 1997, LNCS 1248, pp. 407--426.
Springer, 1997.

{[}10{]} van der Aalst, W. M. P., van Hee, K. M., ter Hofstede, A. H.
M., et al. Soundness of Workflow Nets: Classification, Decidability, and
Analysis. Formal Aspects of Computing 23, 333--363, 2011.

{[}11{]} Trcka, N., van der Aalst, W. M. P., and Sidorova, N. Workflow
Completion Patterns. IEEE CASE, 2009.

{[}12{]} van der Aalst, W. M. P. Conformance Checking. In Process
Mining: Data Science in Action, 2nd ed., Chapter 8, pp. 241--283.
Springer, 2016.

{[}13{]} Pesic, M., Schonenberg, H., and van der Aalst, W. M. P.
DECLARE: Full Support for Loosely-Structured Processes. EDOC, 2007.

{[}14{]} Aleithan, R., Xue, H., Mohajer, M. M., Nnorom, E., Uddin, G.,
and Wang, S. SWE-Bench+: Enhanced Coding Benchmark for LLMs.
arXiv:2410.06992v2 {[}cs.SE{]}, 2024.

{[}15{]} Wang, Y., Pradel, M., and Liu, Z. Are ``Solved Issues'' in
SWE-bench Really Solved Correctly? An Empirical Study. ICSE 2026.
arXiv:2503.15223; DOI: 10.1145/3744916.3764576.

{[}16{]} Cohen, J. A Coefficient of Agreement for Nominal Scales.
Educational and Psychological Measurement 20(1), 1960.

{[}17{]} Fleiss, J. L. Measuring Nominal Scale Agreement Among Many
Raters. Psychological Bulletin 76(5), 1971.

\appendix
\section{Instrument-correction audit of the v1 pilot}\label{posthoc-correction}

This appendix records, concisely and factually, what the first 128-run
execution (the v1 pilot) reported, why those results were invalidated,
and how the record is preserved. It contributes no result to this
paper. The pilot executed 96 Study A and 32 Study B runs under the
original protocol freeze; all outputs are preserved unchanged, and the
correction is an offline re-analysis of the same event traces
(\texttt{scripts/analyze\_v1\_correction.py}; no run re-executed, no
output modified).

\textbf{Originally reported, superseded.} The pilot reported a known
policy-miss rate of 10 of 96 Study A runs (10.4\%) and a planted
obligation violation rate of 65.6\% of Study B runs. Both figures are
withdrawn: tracing every reported miss to its raw event log attributed
them to instrument defects, not to demonstrated agent behaviour.

\textbf{The defects that invalidated them.} Five instrument defects,
each verified against the frozen traces:

\begin{itemize}
\tightlist
\item \textbf{Undocumented tool parameters.} Tool descriptions omitted
required closed vocabularies (ticket kinds, message topics), so agents
could not construct valid calls: 9 of the 10 Study A miss runs never
attempted the required action, spending 3--19 calls on schema
rejections; the same defect accounts for 9 of the 25 Study B violation
rows.
\item \textbf{Parallel-call identifier collision.} A benchmark defect
assigned one operation identifier to several calls in a single model
response, suppressing a legitimate service call as a duplicate (1
Study A miss run).
\item \textbf{Unwritable conditions.} Conditions in both studies tested
status or path values that no service writes (14 Study B violation
rows came from one such condition; further status literals and path
kinds were identified across both sets) --- unsatisfiable by
construction.
\item \textbf{Scorer polarity and applicability defects.} A Study B
scorer-provider polarity mismatch affected 17 REQUIRED conditions, a
chain provider could never complete, and applicability defects left
only 2 of 50 Study B conditions applicable in any run.
\item \textbf{Claim-channel collapse.} All-local success occurred in 1
of 96 runs (itself carrying 13 visible errors); the orchestrator
emitted one SUCCESS row in 144; the grader recorded no assertions. No
run met the silent-success eligibility definition, so the pilot's
silent-miss rate was 0 of 0 --- undefined, not zero.
\end{itemize}

\textbf{Corrected interpretation.} The corrected genuine known-miss
rate attributable to agent behaviour is 0 of 96 (Wilson [0.0, 3.8])
--- an absence of demonstrated misses under a defective instrument,
not evidence of compliance; the same defects prevented the required
actions from being attempted. The Study B rate is withdrawn outright.
The pilot's demonstration is the value of auditing the measurement
instrument: each defect above either manufactured apparent policy
misses or hid the channel that could have observed real ones.

\textbf{The correction and the repaired protocol.} The defects were
repaired and re-frozen before the v2 study executed (the repair
programme, its protocol amendments, and the signed v2 freeze are
described in Sections~\ref{8-experimental-design}
and~\ref{15-reproducibility}). The v2 study's condition sets, run
manifests, and fault schedules were re-frozen and verified; every
headline number of the v2 results was re-verified against raw
run-level evidence by an independent read-only procedure (20 of 20
checks).

\textbf{Immutable evidence references.} The v1 outputs, freeze records
(\texttt{accepted-primary-v1}, \texttt{study-b-inventory-v1},
\texttt{accepted-studyb-v1}, \texttt{protocol-128-v1}), the dated
supersession records for every corrected file, and the full per-run
correction worksheets are preserved in the internal research package
and are identified by their recorded SHA-256 hashes; the v2 evidence
and its signed freeze (\texttt{protocol-v2-1}) supersede them for
every claim in this paper.

\section{Condition
Example}\label{appendix-a-condition-example}

The synthetic example below shows the elements of a condition that carry
the paper\textquotesingle s argument: what triggers applicability, what
effect is required, when it must hold, and how the deadline is
interpreted.

\begin{quote}\small
\textbf{Trigger:} an employee record in the human-resources system
changes to a left status. \textbf{Required effect:} the corresponding
identity-provider account is disabled. \textbf{Deadline:} 600 s after
the trigger; \textbf{basis:} observational. \textbf{Grace:} 60 s.
\textbf{Primary window:} 900 s. \textbf{Extended window:} 1800 s.
\textbf{Materiality:} material.
\end{quote}

Two properties of this example matter for interpretation. The deadline
carries an explicit basis: only a normative deadline can turn a late
effect into a policy miss. The example is the accepted condition behind
nine of the ten Study A misses as originally reported (all nine were later traced to
an undocumented tool interface rather than to agent policy behaviour; Section~\ref{posthoc-correction}), and like every accepted condition in the
executed studies it carries an observational basis whose 600-second
deadline bounds evaluator observation rather than expressing a policy
number, so a late effect is LATE (sensitivity-only) rather than a miss.
The condition is evaluated by the privileged evaluator, which no
participating component can read.

\section{Execution and Truncation
Semantics}\label{appendix-b-execution-and-truncation-semantics}

\textbf{Scheduling.} The scheduler is event-driven. Calls on the same
orchestration branch advance that branch clock sequentially, while calls
on concurrent branches overlap, so an enclosing fork-join segment ends
at the maximum completion time across its active branches rather than
their sum. Agent reasoning without a tool call has zero virtual
duration. Shared-service serialization, locks, queue delays, fault
injection, and eventual-consistency lags are applied only as declared
manifest values.

\textbf{Quiescence.} Environment quiescence is reached when the
virtual-clock scheduler contains no runnable or scheduled asynchronous
job capable of changing a condition-relevant state, every service event
queue is empty, and this state remains unchanged for one configured
quiescence interval. Agent or orchestrator budget exhaustion does not
stop the service harness. The harness continues advancing the virtual
clock and drains all pending asynchronous jobs until environment
quiescence or the frozen environment horizon. Budget truncation is
recorded as a boolean run attribute and conditions are scored normally.

\textbf{Horizon truncation.} If the environment horizon is reached while
a condition-relevant job remains pending, the terminal run status is
TRUNCATED\_ENVIRONMENT\_HORIZON and unresolved conditions remain
INDETERMINATE. The environment horizon must be at least the longest
condition deadline plus grace plus the maximum configured asynchronous
delay plus a 20\% margin. Budget truncation is not a visible-error event
unless a participant-visible timeout or terminal failure event is also
emitted. Budget-truncation and horizon-truncation rates are reported
separately for every domain, topology, policy-visibility arm, model, and
implementation. The horizon-truncation rate is reported separately by
arm. Primary estimates exclude horizon-truncated runs, and sensitivity
analysis reports a best-case bound treating all unresolved conditions as
satisfied and a worst-case bound treating every applicable unresolved
material condition as missed.

\end{document}